# Large language model priors for small-sample mode choice modelling

Bowen Dong[a,*], Zhong Cao[b], Heng Du[a], Songxue Liu[a], Yuxuan Xing[a], Shouyang Liu[a]

[a] China Academy of Urban Planning and Design, 5 Chegongzhuang West Road, Haidian District, Beijing 100044, China

[b] Department of Civil and Environmental Engineering, University of Michigan, 2350 Hayward Street, Ann Arbor, MI 48109-2125, USA

* Corresponding author: Bowen Dong (bowenboychun@163.com).

*Author preprint. Not peer reviewed.*

## Abstract

Limited human choice data can undermine prediction and preference estimation in mode choice models. This study examines whether choices generated by a large language model (LLM) can provide parameter priors that are updated with small human samples. We compare global borrowing (F) and group-selective borrowing (S) with a weak-prior baseline (W) using identical human observations in Swissmetro and a Chilean interurban survey. Both approaches reduce mean test log loss across 12 sample sizes from 20 to 200 respondents. At 20 respondents, reductions are approximately 3.4% in Swissmetro and 8.7% in Chile. Borrowing models with 20 and 35 respondents, respectively, match or improve on the mean prediction loss of W with 50 respondents, using 60% and 30% fewer human response sets. These efficiencies concern choice responses given available respondent profiles and travel scenarios. At 20, 35 and 50 respondents, all seven directly borrowed coefficient ratios in each case have lower root mean square deviations from full-training-pool estimates, although improvements in original utility coefficients vary. Global and group-selective borrowing have similar predictive performance. The findings show how generated choices can become adjustable behavioural information for mode choice estimation with limited human data, with potential applications in preparing and updating activity-based model parameters.

[1] Abbreviations: ABM, activity-based model; LLM, large language model; MAP, maximum a posteriori; NUTS, No-U-Turn Sampler; RMSE, root mean square error. W denotes the weak-prior baseline, F global borrowing and S group-selective borrowing.

# 1. Introduction

Travel behaviour models describe how people choose between alternatives that differ in time, cost, service conditions and personal constraints. Their use in travel prediction and transport appraisal depends on estimating these relationships from observations (Train, 2009). For a particular population, corridor or narrowly defined decision, available choice records may be too limited to distinguish attribute effects reliably. This study asks whether auxiliary behavioural information can improve prediction and preference estimation when collecting additional human choices is difficult.

The question is especially relevant to activity-based travel demand models (ABMs). These link activity participation, travel frequency, destination, scheduling and mode-choice submodels into activity–travel chains (Castiglione et al., 2015). Each component requires behavioural parameters, while dividing a survey by population, purpose and decision stage reduces the observations available to individual submodels. Established applications combine local surveys, transferred coefficients and accumulated calibration experience rather than estimating every parameter from scratch (Gliebe et al., 2014). New or data-poor cities may lack this parameter base even when population, land-use and transport-supply data are available.

The information needed is also demanding. Activity–travel surveys link individuals and households with activity sequences, locations, times and modes. Location traces supplement movement records (Wolf et al., 2001), but do not generally identify unchosen alternatives, temporary constraints or decision considerations. Models can infer preferences without asking respondents to verbalise every reason, yet still need comparable alternatives and contextual information. Survey burden and privacy requirements further motivate efficient use of available records (Castiglione et al., 2015; Standing Committee of the National People’s Congress, 2021).

Large language models (LLMs) offer a distinct auxiliary information source. Given personal characteristics, travel tasks and alternatives, they generate contextual choices whose attribute responses and time–cost trade-offs can resemble human patterns (Mo et al., 2026; Yan et al., 2026). The modelling question extends beyond whether an LLM predicts a particular answer correctly: can information extracted from its choices improve a statistical model after adjustment using limited human data? Bayesian information borrowing provides a basis for this combination. Source distributions express parameter knowledge and uncertainty, while human choices update both preferences and the influence of that information (Hobbs et al., 2011).

We estimate source parameters from contextual LLM choices, construct priors on attribute coefficients relative to the absolute cost coefficient, and update them using human responses. The ratio representation reduces the influence of common coefficient rescaling across sources. Global borrowing (F) treats eligible parameter groups jointly; group-selective borrowing (S) allows different activation states. Both are compared with a common weak-prior baseline (W) using identical human choice records, separating the contribution of source information from an increase in target training answers.

Three questions guide the study: whether LLM priors improve prediction with the same human sample; whether fewer human responses can reach a larger-sample model's mean prediction performance; and whether small-sample behavioural trade-offs move closer to full-training-pool estimates. We examine these questions using fixed-coefficient multinomial logit for Swissmetro and panel random-intercept mixed logit for a Chilean interurban survey. The contribution is an evaluated route from contextual LLM choices to human-updatable parameter priors, assessed jointly through prediction, human-response efficiency and behavioural estimation. This provides mode-choice evidence for using generated information in the parameter preparation and localisation of activity-based models.

## 2. Related research and study positioning

### 2.1. External information and local behavioural estimation

Model transfer and updating provide an established basis for using external behavioural information. Koppelman et al. (1985) found that updating alternative-specific constants with limited local data, followed by adjustment of a common scale, improved transferred-model prediction. Karasmaa and Pursula (1997) compared updating methods for mode choice and trip distribution in Helsinki, finding favourable small-sample performance from Bayesian updating and joint-context estimation, depending on coefficient differences and data quality. Santoso and Tsunokawa (2010) likewise showed the importance of addressing transfer bias when transferring work-trip mode-choice models between developing-country cities.

ABM transfer research indicates that some coefficients can be retained while locally sensitive components are re-estimated or calibrated; transferability varies by decision stage and data availability (Gliebe et al., 2014). The practical issue is therefore which relationships can be borrowed and which need local evidence. LLM-generated choices may supplement this information base where a directly transferable historical model is unavailable. Their value should be judged by target-population predictions and parameter estimates, rather than treated as a substitute for established transfer and calibration procedures.

### 2.2. Behavioural information in contextual LLM choices

Mo et al. (2026) compared zero-shot prompting, prompt optimisation using human behavioural examples, and embeddings with supervised learning for mode and trip-purpose prediction. Direct prompting used no human answers as demonstrations and was competitive with small human samples. Diagnostic experiments showed responses to supplied time and cost structures. Yan et al. (2026) estimated values of travel time from zero-shot LLM rankings, observing responses to income, trip purpose and time–cost conditions, some consistent with human-survey findings. Voltes-Dorta and Suau-Sanchez (2025) estimated logit preferences from generated airline-ticket choices and reported plausible signs and willingness-to-pay measures. These studies motivate extracting attribute relationships, rather than assessing generated answers only as individual predictions.

How human information enters matters for interpreting the gains. The zero-shot approach of Mo et al. (2026) used domain-reasoning prompts, whereas their textual-gradient approach used human labels to optimise prompting. Liu et al. (2026a) inferred personas from human choices and learned their allocation to improve alignment. Context provision, label-driven prompt learning and later statistical updating represent different information conditions. Here, source choices are generated from personal and task information without supplying the corresponding human choice answers; those answers enter the subsequent target likelihood. Evaluation concerns the resulting behavioural model, not the plausibility of the LLM responses alone.

### 2.3. From generated information to adjustable priors

LLM knowledge can enter parameter space directly or through generated observations. AutoElicit elicits regression-coefficient priors from task and variable descriptions and combines multiple prompts before updating with observed data (Capstick et al., 2025). Gouk and Gao (2024) linked generated feature–label information to logistic-regression parameters through a knowledge likelihood. We adopt an observation-based route, estimating a behavioural model from contextual choices. Riegler et al. (2025) found useful LLM judgements about regression directions but identified calibration problems in suggested prior dispersion. Source-estimation uncertainty and applicability to the target population therefore need separate treatment.

Adaptive borrowing addresses the latter issue. Hobbs et al. (2011) allowed historical borrowing to vary with compatibility with current data; Schmidli et al. (2014) used a weak-information mixture component to accommodate prior–data conflict. We combine LLM-derived source distributions with common weak priors and allow human choices to update their use. Global and group-selective structures test whether treating potentially different parameter groups separately offers additional value. Their complexity is not itself evidence of better prediction.

Recent research also examines preference estimation after calibrating synthetic choices using limited human data (Liu et al., 2026b). Our focus is the downstream value of a generated parameter source under fixed human-data conditions: predictive gains, the number of human responses needed to match baseline performance, and proximity of behavioural trade-offs to full-sample estimates. This positions LLM-prior construction within established borrowing methods and evaluates its practical contribution in two travel-behaviour settings.

## 3. Methodology

### 3.1. Source choices and attribute–cost priors

The LLM generates choices from personal characteristics, travel tasks and alternatives, forming source data $D_L$; the available target human choices form $D_H$. Source parameters and uncertainty define priors for the target model. Human choices subsequently update the parameter distributions and the degree of borrowing. Final predictions come from the statistical behavioural model, not directly from the LLM. All tasks from one respondent remain a cluster. Source construction uses characteristics and scenarios for a wider part of the training pool than a particular target subsample; the sample constraint concerns human choice answers entering target estimation.

Discrete-choice coefficient magnitudes reflect preferences and utility-scale normalisation (Train, 2009). We define priors primarily on attribute coefficients divided by the absolute cost coefficient to reduce common scale differences. Let $b$ contain non-cost coefficients, $s$ be the cost magnitude and $\theta$ their ratios:

$$s=\exp(\eta), \beta_c=-s, \theta_k=\frac{b_k}{s}, b_k=s\theta_k. (1)$$

The transformation enforces a negative cost coefficient. Ratios are unchanged by a common positive rescaling of all coefficients, although their interpretation still depends on variable units and coding. The behavioural vector is $q=(\eta,\theta,\ell)$, where $\ell=log\sigma$ appears only in Chile and $\sigma$ is the standard deviation of alternative-specific random intercepts. All models share independent weak-prior blocks: $\eta$ is normal with mean zero and standard deviation 2, the ratio vector is zero-centred normal with covariance $100\,I$, and Chilean $\ell$ is normal with mean zero and standard deviation 1.5 (Supplementary Eq. S1). The ratio vector has eight components for Swissmetro and nine for Chile; seven in each case receive source components.

Source and target models use the same utility specifications, coding and units. Fitting the LLM-choice likelihood with the common weak prior gives a joint maximum a posteriori (MAP) estimate, whose ratio components define the source centres. Source uncertainty is summarised through respondent-level resampling and the case-specific covariance construction in Supplementary Section S1. The resulting source centres and covariance blocks are held fixed during human updating.

Eligible ratios are divided into $G$ non-overlapping behavioural groups. For group $g$, the source Gaussian density $Q_{Lg}$ has centre $\mu_{Lg}$ and covariance block $\Sigma_{Lg}$ for that group. Borrowing retains within-group dependence but does not directly incorporate cross-group covariance. Source centres and covariances remain fixed across target sample sizes. Supplementary Section S1 supplies the source-estimation expression and full prior specification.

### 3.2. Global and group-selective borrowing

Each eligible group has an inactive component $\pi_{0g}$, its common weak prior, and an active component combining that prior with discounted source information (Hobbs et al., 2011; Schmidli et al., 2014). A continuous strength $a$, shared across groups, has a Beta(2, 2) prior:

$$\pi_{1g}(\theta_g \mid a) = \frac{\pi_{0g}(\theta_g) Q_{Lg}(\theta_g)^a}{\int \pi_{0g}(u) Q_{Lg}(u)^a \, du}. (2)$$

The normalising denominator is retained when comparing strengths and activation states. At zero strength the active component reduces to the weak prior; increasing strength reinforces the source constraint. Both factors are Gaussian, giving the closed-form active mean and covariance in Supplementary Eq. S3. The active component's centre and dispersion depend jointly on the source, weak prior and strength, so strength is not a fixed percentage of LLM influence in the final coefficients.

Let $\psi$ contain parameters without direct borrowing, with prior $p_0$, and reorder $q$ into $\psi$ and the eligible groups. W uses only these common weak priors. F switches all eligible source groups off or on jointly, assigning prior probabilities of one-third and two-thirds to the two states. With $\pi_a$ denoting the strength prior, its joint prior is

$$\pi_F(q, a) = p_0(\psi) \pi_a(a) \left[ \frac{1}{3} \prod_{g=1}^{G} \pi_{0g}(\theta_g) + \frac{2}{3} \prod_{g=1}^{G} \pi_{1g}(\theta_g \mid a) \right]. (3)$$

S assigns each group an indicator $z_g$. Conditional on an activation probability $\rho$, the indicators are independent Bernoulli variables, with $\rho$ having a Beta(2, 1) prior. Integrating out $\rho$ gives the weight for each specific configuration $z$:

$$\begin{gathered} \pi_S(q, a) = p_0(\psi) \pi_a(a) \sum_{z \in \{0,1\}^G} w(z) \prod_{g=1}^{G} \pi_{z_g g}(\theta_g \mid a), \\ w(z) = \frac{B(2+k, 1+G-k)}{B(2,1)}, k = \sum_{g=1}^{G} z_g. \end{gathered} (4)$$

Here B(·,·) is the beta function and $k$ counts active groups. S sums over all configurations, with one common continuous strength for the active groups. The case configurations have five groups and 32 states for Swissmetro, and three groups and eight states for Chile. F and S both assign each eligible group a marginal prior activation probability of two-thirds, while distributing joint probability differently across fully and partially active configurations.

Inactive source components leave the corresponding coefficients in the human likelihood; they do not remove attributes. Supplementary Table S1 summarises W, F and S.

### 3.3. Human updating and posterior prediction

For respondent $i$ in task $t$, systematic utility $V_{itj}$ yields probabilities over the available alternatives $A_{it}$:

$$P_{itj}(q, u_i) = \frac{\exp\{V_{itj}(q, u_i)\}}{\sum_{h \in A_{it}} \exp\{V_{ith}(q, u_i)\}}, j \in A_{it}. (5)$$

Swissmetro has fixed coefficients. Chile adds alternative-specific random intercepts to fixed attribute slopes, with $u_i$ standard trivariate normal and intercept vector $\sigma u_i$ shared by a respondent's tasks. With observed choice $y_{it}$ and valid task set $T_i$, the likelihoods are

$$\begin{matrix} L_H^{Swiss}(q) = \prod_i \prod_{t \in T_i} P_{it, y_{it}}(q), \\ L_H^{Chile}(q) = \prod_i \int [\prod_{t \in T_i} P_{it, y_{it}}(q, u_i)] \phi_3(u_i; 0, I_3) d u_i. \end{matrix} (6)$$

The Chilean likelihood multiplies task probabilities before integrating over the shared intercepts, retaining within-person dependence (Train, 2009). Its task set contains travel decisions only, so estimation concerns mode choice conditional on travelling. The source prior and human likelihood give

$$p_M(q, a \mid D_H, D_L) = \frac{L_H(q) \pi_M(q, a \mid D_L)}{\int \int L_H(q') \pi_M(q', a' \mid D_L) d q' d a'}, M \in \{F, S\}. (7)$$

Source information is fixed in the priors, and primed variables denote integration variables. W analogously normalises its weak prior times the same human likelihood, without a strength parameter. Continuous parameters are sampled using NUTS (Hoffman and Gelman, 2014), with discrete borrowing states summed out. Joint sampling of Chilean training respondents' latent intercepts provides the corresponding marginal posterior. Equivalent parameterisations retain the required Jacobians.

For new respondents, the conditional probability given global parameters is averaged over the posterior:

$$\overline{P}_j = \int \int \widetilde{P}_j(q) p_M(q, a \mid D_H, D_L) dq da. (8)$$

Swissmetro uses fixed-coefficient probabilities conditional on global parameters. Chile first integrates over the population random-intercept distribution, without using test respondents' answers to estimate their personal intercepts. W omits integration over strength. Predictive log loss is then calculated from the posterior mean probability assigned to each observed test choice:

$$LogLoss = -\frac{1}{N_{test}} \sum_{r=1}^{N_{test}} \log \overline{P}_{r, y_r}. (9)$$

Here $N_{test}$ is the number of test choice records and the indexed probability corresponds to the observed choice. Probabilities are averaged before taking negative logarithms, rather than evaluating the mean coefficient vector or averaging draw-level losses. Lower LogLoss indicates higher average log probability assigned to observed choices. Posterior group-activation probabilities and effective strengths describe source use; effective strength is the joint posterior expectation of activation times continuous strength, not the product of their separate means (Supplementary Eq. S4).

## 4. Data and experimental design

### 4.1. Surveys and behavioural specifications

Swissmetro is a stated-preference survey comparing conventional rail, car and a proposed underground maglev system in Switzerland (Bierlaire et al., 2001; Antonini et al., 2007). Of 10,728 public records from 1,192 respondents, excluding missing choice labels and retaining tasks with all three alternatives available leaves 9,036 choices from 1,004 respondents. Each contributes nine tasks. The nine-parameter multinomial logit includes Swissmetro and car constants relative to rail; common time and cost coefficients; headway and Generalabonnement (GA) pass effects; and age, luggage and seating-layout effects in rail, car and Swissmetro utilities, respectively. Time, cost and headway are divided by 100. For GA holders, rail costs are coded as zero marginal per-trip costs, with pass ownership entering utility separately.

The Chilean online stated-preference survey was conducted along the Santiago–Rancagua corridor in May 2026 (González-Aguilera et al., 2026). All 420 respondents contribute valid travel records from 12 main tasks. Removing check questions and no-travel records leaves 4,876 choices among train, intercity bus and rural microbus. Task-specific availability accommodates cases without a microbus alternative. Following the data authors' panel specification, 10 fixed coefficients comprise two constants relative to train and eight attributes: in-vehicle time, fare, last-mile time, headway, maximum departure delay, crowding, air conditioning and on-board vendors. Alternative-specific respondent random intercepts, shared across that respondent's tasks, capture panel dependence; slopes are fixed. Times are divided by 10 and fares by 1,000, with fares reflecting individual discount eligibility. This study used existing public survey datasets and did not recruit new human participants.

| Item | Swissmetro | Chilean interurban survey |
| --- | --- | --- |
| Valid human choices | 1,004 respondents; 9,036 tasks | 420 respondents; 4,876 tasks |
| Human training pool | 803 respondents; 7,227 tasks | 260 respondents; 3,022 tasks |
| Fixed human test set | 201 respondents; 1,809 tasks | 160 respondents; 1,854 tasks |
| LLM source choices | 760 respondents; 6,840 tasks | 260 respondents; 3,120 tasks |
| LLM main tasks per respondent | 9 | 12 |
| Evaluated modes | Conventional rail, Swissmetro, car | Rail, intercity bus, rural microbus |
| Behavioural specification | Fixed-coefficient multinomial logit | Panel random-intercept mixed logit |

Table 1. Data coverage and analytical scope.

Note: LLM source datasets use training-pool respondent profiles and scenarios. Generated choices are separate from the human responses used in target estimation. Counts refer to valid records in each analysis.

### 4.2. LLM source construction and borrowing configuration

Both sources were generated with DeepSeek in an assigned respondent role using personal characteristics, travel context and stated-choice scenarios. Swissmetro prompts included existing travel modes and reconstructed reference trips; Chilean prompts included habitual travel, attitudes and service satisfaction. The retained sources contain 760 respondents with nine tasks and 260 respondents with 12 main tasks, respectively. Corresponding human choice answers were not supplied in generation requests. Generated choices enter the source likelihood; accompanying textual reasons are not used in estimation.

The same source is used at every human sample size. Source contexts cover a broader part of the training pool than a particular target subsample, so sample efficiency refers to the human choice responses used in target estimation. Supplementary Sections S1 and S7 describe source estimation, generation settings and source parameter summaries.

Table 2 defines the source-covered parameters. F and S use the same source information and weak priors within each case. Source components constrain selected ratios; other parameters remain in the full utility and are updated jointly through the human likelihood. The comparison therefore changes the borrowing structure, not the human observations or the available source dataset.

| Setting | Swissmetro | Chilean interurban survey |
| --- | --- | --- |
| Groups covered by source components | Constants, time, headway, age, service | Time, service, comfort |
| Directly borrowed coefficient ratios | 7 | 7 |
| Groups and state combinations in S | 5 groups; 32 combinations | 3 groups; 8 combinations |
| Parameters with common weak priors only | Cost magnitude; GA-pass ratio | Cost magnitude; constant ratios; random-intercept standard deviation |
| Global-state prior weights | All off: 1/3; all on: 2/3 | All off: 1/3; all on: 2/3 |
| Shared continuous borrowing strength | a ~ Beta(2, 2) | a ~ Beta(2, 2) |

Table 2. Case-specific parameters within the common borrowing framework.

Note: The Chilean service group contains last-mile time, headway and maximum departure delay; comfort contains crowding, air conditioning and on-board vendors. Constants retain common weak priors in Chile. Each eligible group has prior activation probability 2/3 in F and S.

### 4.3. Shared sampling design and model estimation

Human data are divided by respondent into training and fixed test sets (Table 1), keeping each person's tasks together. Each case has 10 nested training-sample sequences, referred to as paths. A path is a random ordering of training-pool respondents; the first B people and all their valid choices form the sample at size B. W, F and S use identical records within each path. These repetitions assess variation in training-sample composition within the available survey.

The main analysis uses 20, 25, 35, 40, 50, 60, 75, 90, 100, 125, 150 and 200 respondents. At each B, results are averaged equally over the common set $C_B$ of training repetitions with valid estimates for all three models. The number of repetitions, K, is reported with each comparison. Full-pool W estimates from 803 Swissmetro and 260 Chilean respondents provide parameter references. Supplementary Section S3 gives numerical criteria and coverage; results for 10 and 30 respondents are reported separately in Supplementary Table S6.

Posterior estimation uses four-chain, double-precision NUTS with common convergence, effective-sample-size and divergence criteria. Predictions use 1,000 posterior draws, with Chilean random effects integrated over their population distribution by Gauss–Hermite quadrature. Human test choices are used for predictive scoring and do not enter parameter estimation or estimation of test respondents' random effects. ChatGPT and Codex (OpenAI) assisted with the development of model-estimation and plotting code; numerical results and data visualisations were obtained by executing the stated statistical procedures. Figure 1 summarises the source construction, human updating and evaluation procedure.

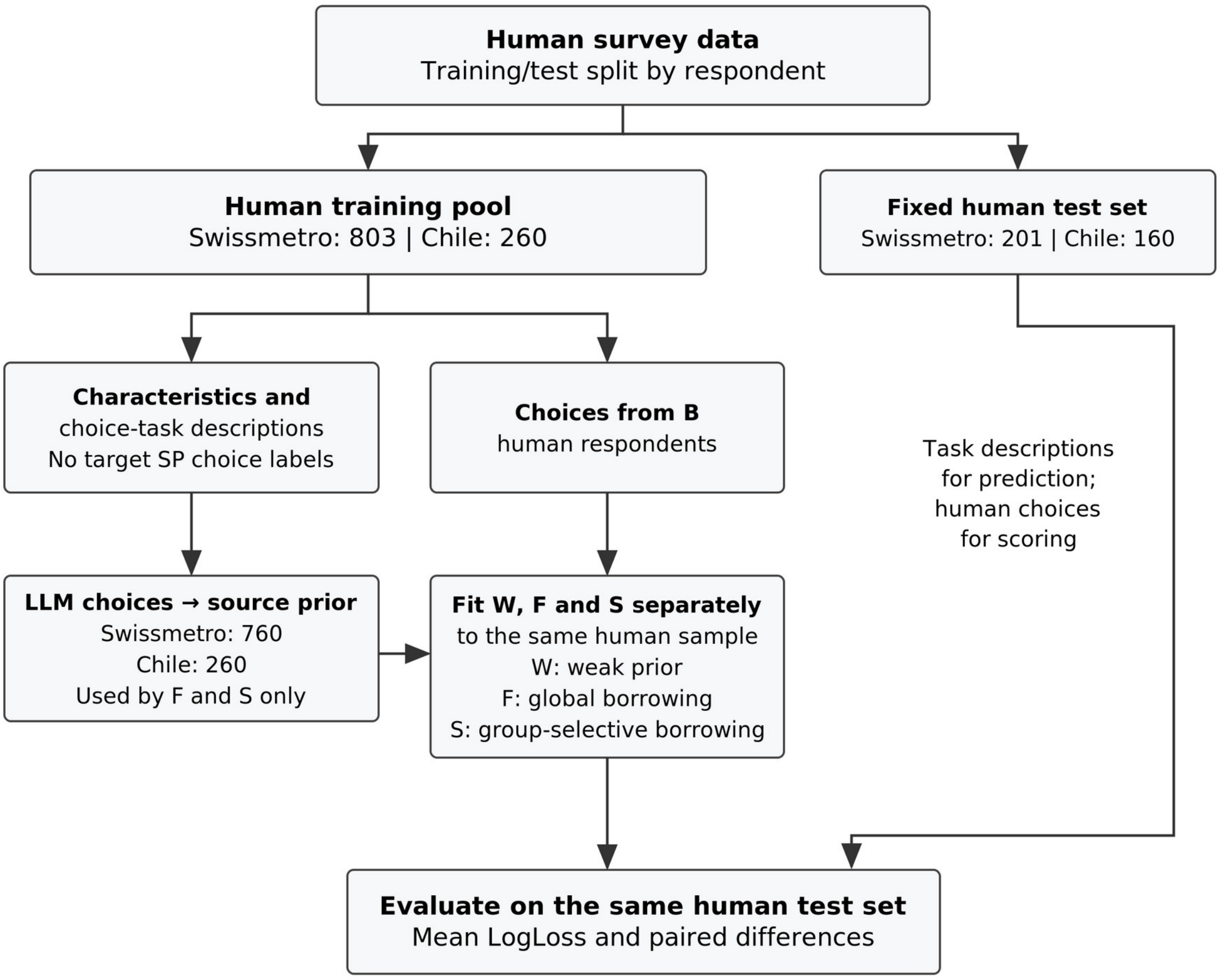

Fig. 1. Source-prior construction, human-data comparison and predictive evaluation. ChatGPT and Codex (OpenAI) assisted with the code used to prepare the workflow diagram.

## 4.4. Prediction, sample efficiency and parameter evaluation

LogLoss is the primary predictive metric. The Brier score sums squared differences between mode probabilities and choice indicators over available alternatives; classification accuracy is the proportion whose highest-probability mode matches the observed choice. Each model is scored on valid test tasks before scores are averaged over common paths. Loss differences are borrowing-model loss minus W loss on the same paths. Relative LogLoss reductions subtract the borrowing-model mean loss from W's mean loss and divide by the latter, expressed as percentages. Accuracy differences are reported in percentage points. Supplementary Section S2 gives the exact expressions, including the fixed rule for probability ties.

Both cases use 1,000 paired resamples of training paths and test respondents at each B. Resampling retains complete respondent response sets and uses the same weights for W, F and S. Scores are weighted by the number of valid tasks, accommodating differences in Chilean respondents' task counts. The proportion of resamples with lower mean LogLoss for a borrowing model summarises the empirical stability of the improvement within the observed data. Pointwise 95% percentile intervals for same-size and cross-size comparisons are reported in Supplementary Tables S13 and S5, respectively.

Sample efficiency is defined by the smallest tested borrowing-model sample whose mean LogLoss is no greater than that of W at a larger sample size. Comparisons pair the training repetitions available at both sizes and require at least eight pairs. The search uses the 12 tested sizes without interpolation; an absent match is reported as “not observed”. Reductions count complete human response sets used in target estimation, given the available source contexts.

Parameter evaluation compares each fit's posterior mean with the corresponding full-training-pool W posterior mean. RMSE is the square root of the mean squared deviations across training repetitions, and improvement is its percentage reduction relative to W. MAE and path-specific absolute errors provide complementary summaries. Original coefficients, directly borrowed ratios, value of time and Chilean random-intercept scale are evaluated separately. Nonlinear transformations precede within-fit averaging, and errors with different units are not combined. The full-pool estimate is an empirical reference for parameter comparison. Supplementary Sections S5 and S8 provide detailed estimates and posterior intervals.

# 5. Results

## 5.1. LLM priors improve prediction with equal human samples

F and S have lower mean out-of-sample LogLoss than W at all 12 main sample sizes in both cases. Fig. 2 shows the full learning curves, while Table 3 gives representative small-sample comparisons. At 20 Swissmetro respondents, F and S achieve 0.8409 and 0.8406, compared with W's 0.8703: relative reductions of 3.37% and 3.41%. Corresponding Chilean losses are 0.7937 and 0.7949 versus 0.8702, reductions of 8.79% and 8.66%. Gains therefore occur with identical human choice records rather than additional target responses.

| Case | B | K | W | F | S | F reduction vs W | S reduction vs W |
|---|---|---|---|---|---|---|---|
| Swissmetro | 20 | 9 | 0.8703 | 0.8409 | 0.8406 | 3.37% | 3.41% |
| Swissmetro | 35 | 10 | 0.8687 | 0.8478 | 0.8497 | 2.41% | 2.19% |
| Swissmetro | 50 | 9 | 0.8657 | 0.8525 | 0.8531 | 1.52% | 1.45% |
| Chile | 20 | 5 | 0.8702 | 0.7937 | 0.7949 | 8.79% | 8.66% |
| Chile | 35 | 10 | 0.8315 | 0.7598 | 0.7591 | 8.62% | 8.71% |
| Chile | 50 | 9 | 0.8004 | 0.7539 | 0.7536 | 5.81% | 5.84% |

Table 3. Mean out-of-sample LogLoss at representative small sample sizes.

Note: B is the number of human training respondents; K is the number of paired training repetitions. W, F and S use identical human records within each repetition.

The mean gains are supported by consistent improvement across paired resamples. At 20 respondents, F and S outperform W in 95.5% and 96.2% of Swissmetro resamples and in all 1,000 Chilean resamples. Across the 12 sample sizes, improvement rates range from 88.9% to 99.5% in Swissmetro and from 91.8% to 100% in Chile. Supplementary Tables S3 and S13 report the improvement rates and same-size LogLoss difference intervals, respectively.

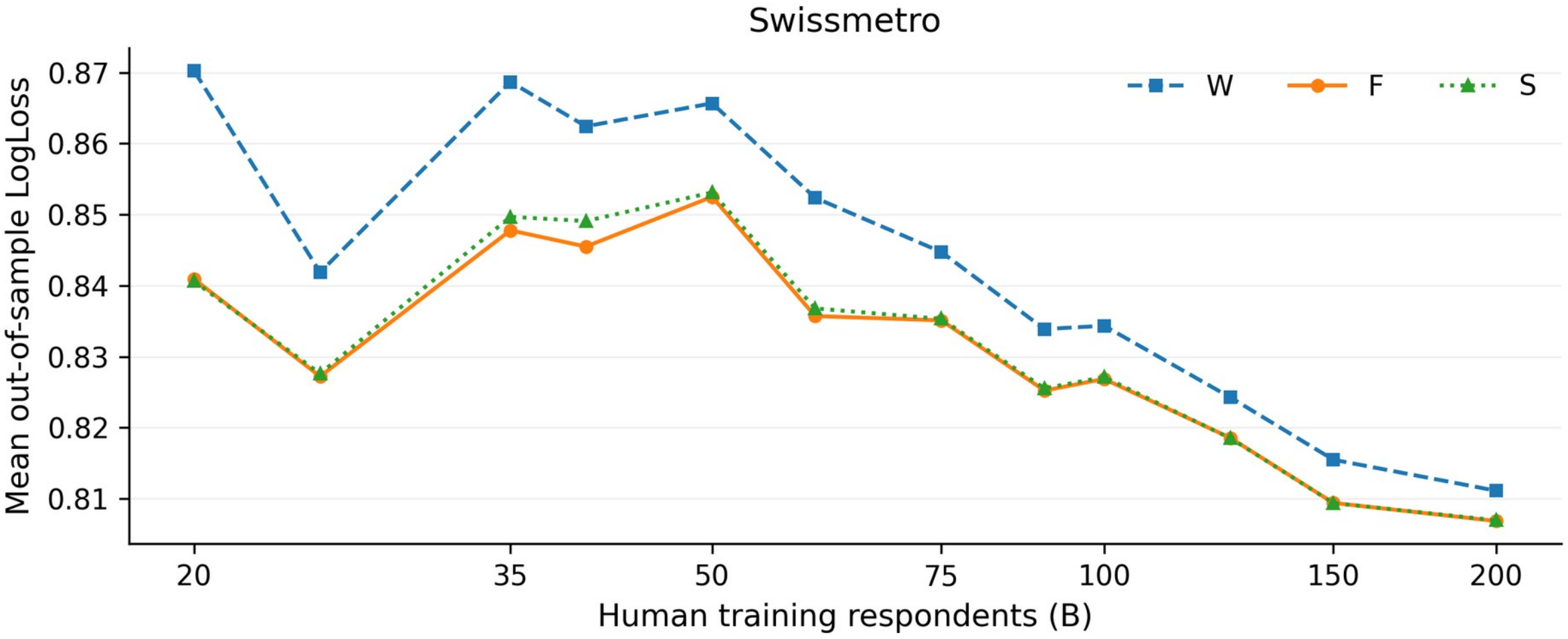

Fig. 2(a). Swissmetro: mean out-of-sample LogLoss for W, F and S.

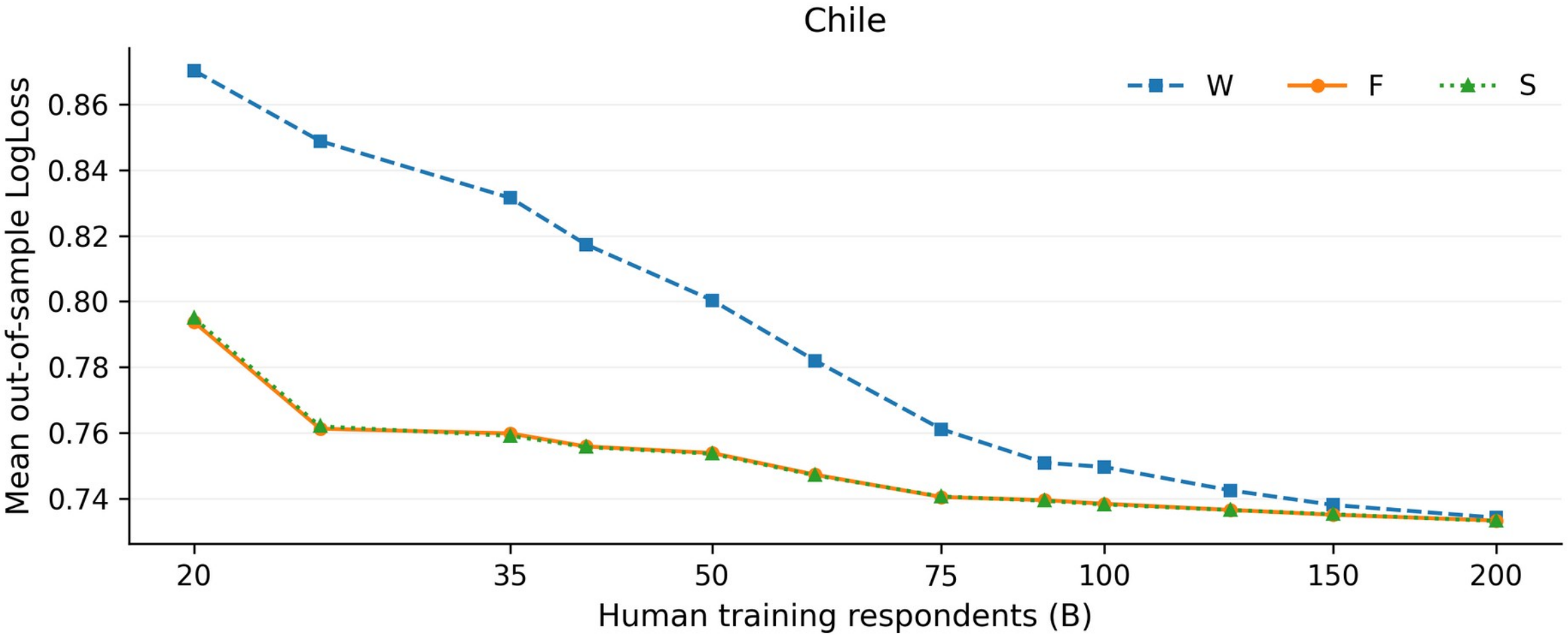

Fig. 2(b). Chile: mean out-of-sample LogLoss for W, F and S.

Note: Each panel covers the 12 main sample sizes. Lines connect mean LogLoss across paired training repetitions at each size. The horizontal axis uses a logarithmic scale.

## 5.2. Benefits are greatest when human choices are scarce

Relative gains generally narrow with sample size. Swissmetro LogLoss reductions are approximately 3.4% at 20 respondents, 1.5% at 50 and 0.5% at 200; Chilean reductions decline from about 8.7% at 20 to 2.7% at 75, 1.5% at 100 and 0.1% at 200. The shrinking gap indicates that the priors are most useful when human choices provide limited information about model parameters.

Brier scores and accuracy provide complementary evidence (Fig. 3). Both improve for F and S at all 12 Swissmetro sizes. In Chile, both models have lower Brier scores at every size and higher accuracy at 10 of the 12 sizes. At 20 respondents, accuracy exceeds W by 4.34 and 4.13 percentage points for Swissmetro F and S, and 11.15 and 11.10 points in Chile; at 50, the respective gains are 1.69 and 1.55, and 3.63 and 3.69 points (Supplementary Table S4). Thus improved probability scores are accompanied by more correct maximum-probability classifications in most comparisons.

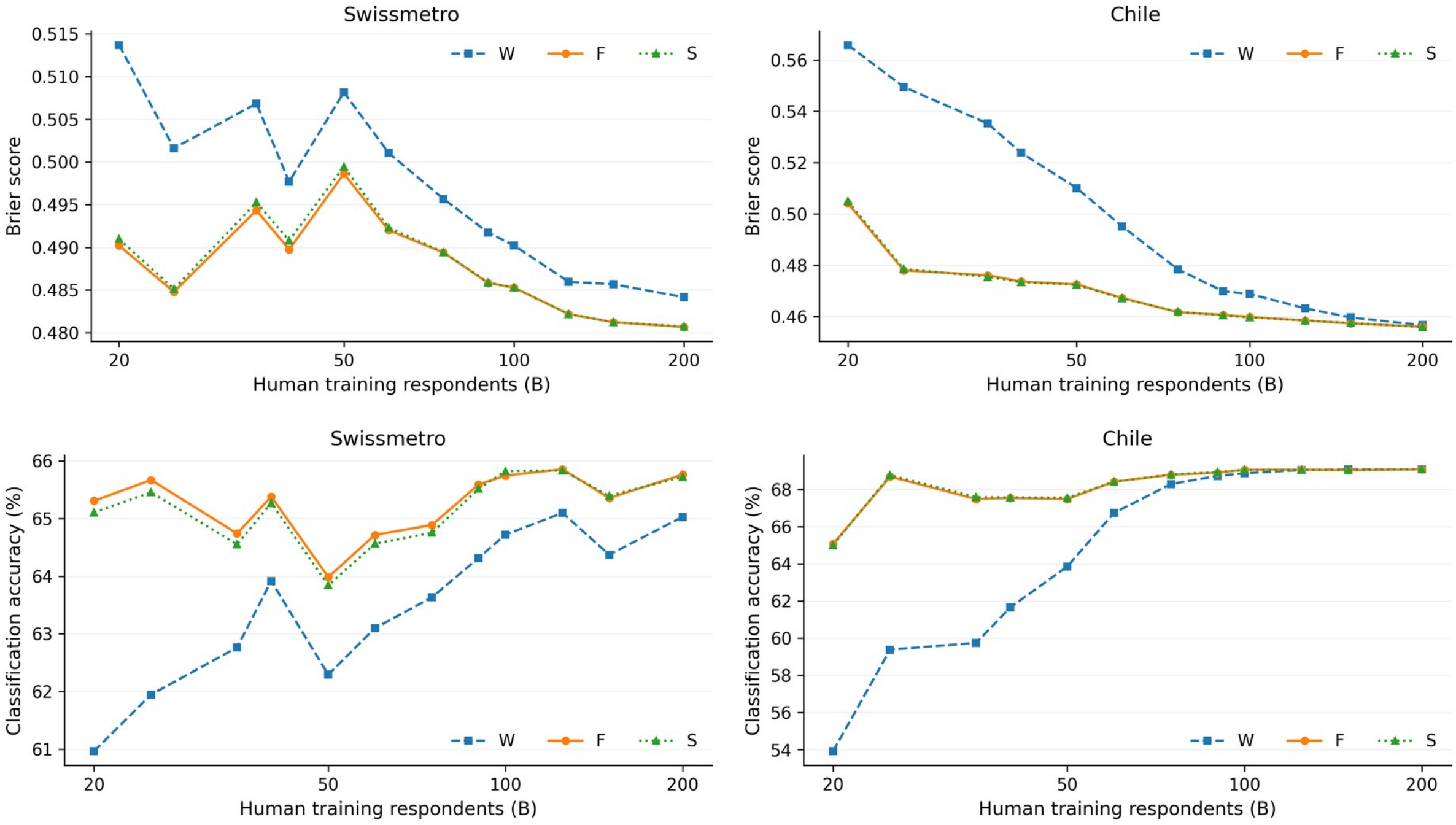

Fig. 3. Brier scores and classification accuracy across human training sample sizes.

Note: Swissmetro is on the left and Chile on the right; Brier scores are above classification accuracy. All panels cover the same 12 main sample sizes.

### 5.3. Fewer human responses reach larger-sample prediction levels

Table 4 shows how the predictive gains translate into human-response efficiency. Both Swissmetro borrowing models with 20 respondents reach a lower mean loss than W with 50 respondents, using 30 fewer response sets, a reduction of 60%. In Chile, both models with 35 respondents meet the same mean target with 15 fewer respondents, a reduction of 30%. These are the smallest tested samples meeting the comparison rule in Section 4.4. The results indicate that parameter information from generated choices can reduce the human responses needed to reach an observed prediction level.

| Case | W sample size | Smallest tested B | K | Mean loss difference F − W | Mean loss difference S − W | Reduction in respondents |
| --- | --- | --- | --- | --- | --- | --- |
| Swissmetro | 50 | 20 | 8 | −0.02332 | −0.02313 | 30 (60.0%) |
| Swissmetro | 75 | 60 | 8 | −0.00872 | −0.00766 | 15 (20.0%) |
| Swissmetro | 100 | 90 | 8 | −0.00575 | −0.00553 | 10 (10.0%) |
| Swissmetro | 150 | Not observed | — | — | — | — |
| Swissmetro | 200 | 150 | 9 | −0.00172 | −0.00174 | 50 (25.0%) |
| Chile | 50 | 35 | 9 | −0.03950 | −0.04025 | 15 (30.0%) |
| Chile | 75 | 35 | 10 | −0.00129 | −0.00204 | 40 (53.3%) |
| Chile | 100 | 60 | 10 | −0.00236 | −0.00257 | 40 (40.0%) |
| Chile | 150 | 125 | 10 | −0.00151 | −0.00154 | 25 (16.7%) |
| Chile | 200 | Not observed | — | — | — | — |

Table 4. Smallest tested borrowing-model samples meeting larger-sample W mean prediction targets.

Note: Means are recalculated on the training repetitions available at both sample sizes. The search requires at least eight pairs and mean LogLoss no greater than W. F and S identify the same minimum sizes. K denotes the number of pairs; “not observed” indicates no smaller tested size meeting the rule. Pointwise 95% bootstrap intervals are reported in Supplementary Table S5.

### 5.4. Global and group-selective borrowing have similar predictive performance

Neither case shows a consistent F–S ordering. Swissmetro mean S−F LogLoss differences at 20, 35 and 50 respondents are −0.00031, +0.00191 and +0.00062; Chilean differences are +0.00116, −0.00075 and −0.00026. Absolute differences across main sizes do not exceed 0.00361 and 0.0012, respectively. The additional predictive difference associated with group selection is generally small relative to both models' small-sample gain over W.

Borrowing summaries provide a compatible interpretation (Supplementary Fig. S1). At 20 respondents, Swissmetro S group-activation probabilities are approximately 0.916–0.989; Chilean time, service and comfort probabilities are 0.949, 0.999 and 0.961. F's global state also mainly favours activation. Effective strength still adjusts: Chilean F values are approximately 0.459, 0.373 and 0.350 at 20, 100 and 200 respondents, versus 0.396, 0.222 and 0.255 for Swissmetro. Retaining a source reference therefore does not mean using it at unchanged strength or a fixed share of final coefficients.

Global borrowing provides an effective, simpler implementation in these applications. S offers flexibility when source relevance differs across parameter groups, but produces little additional predictive gain here.

## 5.5. Small-sample behavioural trade-offs approach full-sample estimates

Beyond prediction, behavioural models describe how travellers value time and service relative to cost. Table 5 assesses whether small-sample estimates approach each case's full-pool W reference. Original coefficients describe effects on the utility scale; attribute–cost ratios express relative relationships, with interpretations depending on coding. Swissmetro has nine original coefficients and seven directly borrowed ratios, and Chile has 10 and seven. Both representations are evaluated rather than treating ratio gains as evidence that every original coefficient improves.

| Case | B | Original coefficients: F | Original coefficients: S | Borrowed ratios: F | Borrowed ratios: S |
| --- | --- | --- | --- | --- | --- |
| Swissmetro | 20 | 6/9 | 6/9 | 7/7 | 7/7 |
| Swissmetro | 35 | 6/9 | 5/9 | 7/7 | 7/7 |
| Swissmetro | 50 | 6/9 | 6/9 | 7/7 | 7/7 |
| Chile | 20 | 9/10 | 9/10 | 7/7 | 7/7 |
| Chile | 35 | 10/10 | 10/10 | 7/7 | 7/7 |
| Chile | 50 | 10/10 | 10/10 | 7/7 | 7/7 |

Table 5. Numbers of parameters with lower reference RMSE than W.

Note: Numerators count improved parameters; denominators give the number evaluated. Original coefficients and ratios are separate representations. Value of time converts the existing time ratio and is not counted again. Supplementary Tables S7 and S8 report time-value and original-coefficient details.

At 20, 35 and 50 respondents, both models reduce reference RMSE for all 14 directly borrowed ratios across the two cases. At 20 Swissmetro respondents, time-ratio reductions are 90.89% for F and 90.20% for S; car-luggage reductions are 91.21% and 90.10%. Chilean time-ratio reductions are 98.25% and 97.07%, and headway reductions 98.91% and 98.98%. Constants where borrowed, last-mile time and other service attributes also improve, and all seven ratios in each case retain lower RMSE at 50 (Fig. 4). The information supplied by the priors thus assists several interpretable relationships, not just one predictive score.

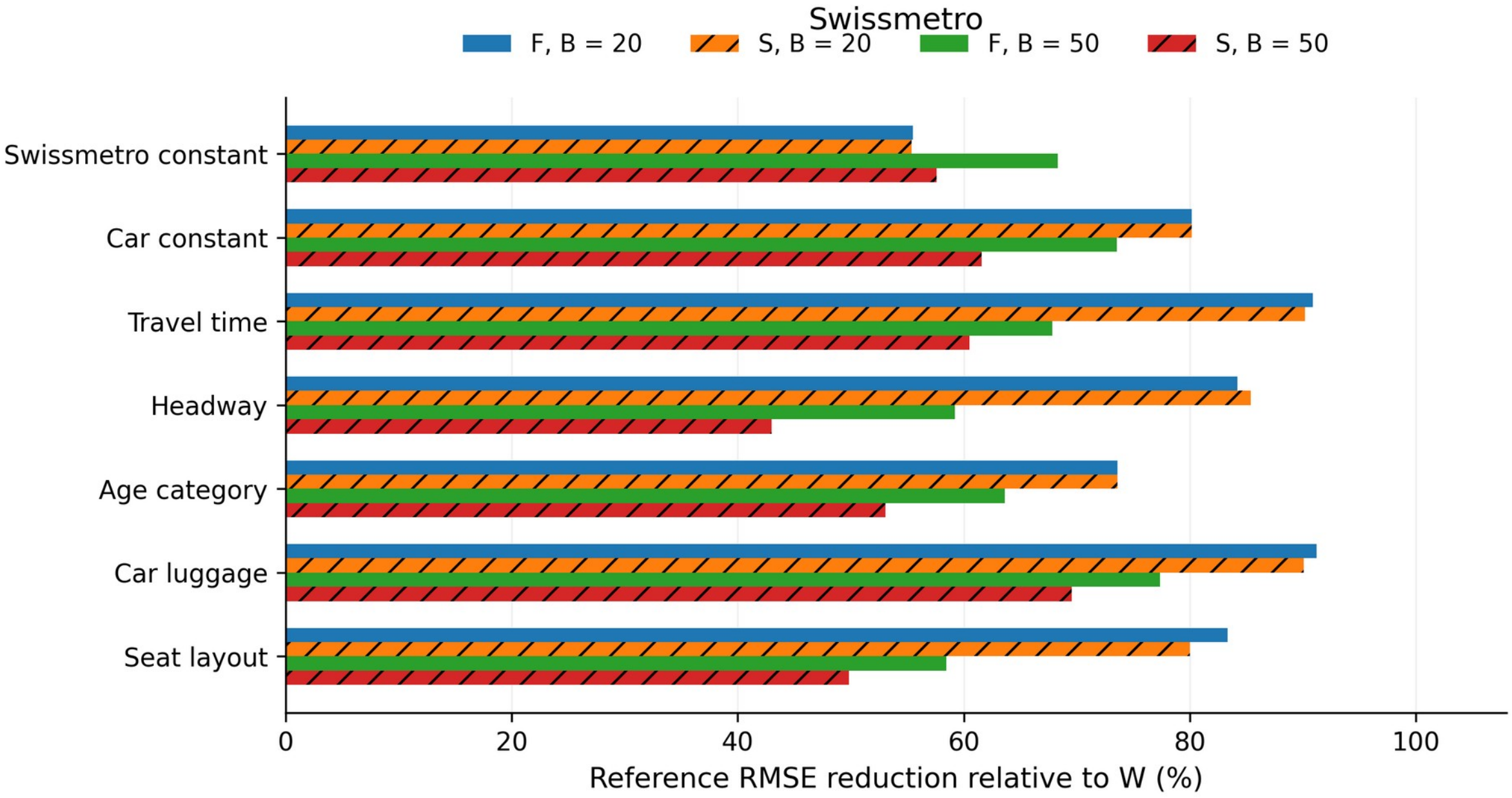

Fig. 4(a). Swissmetro: reference RMSE reductions for all directly borrowed ratios.

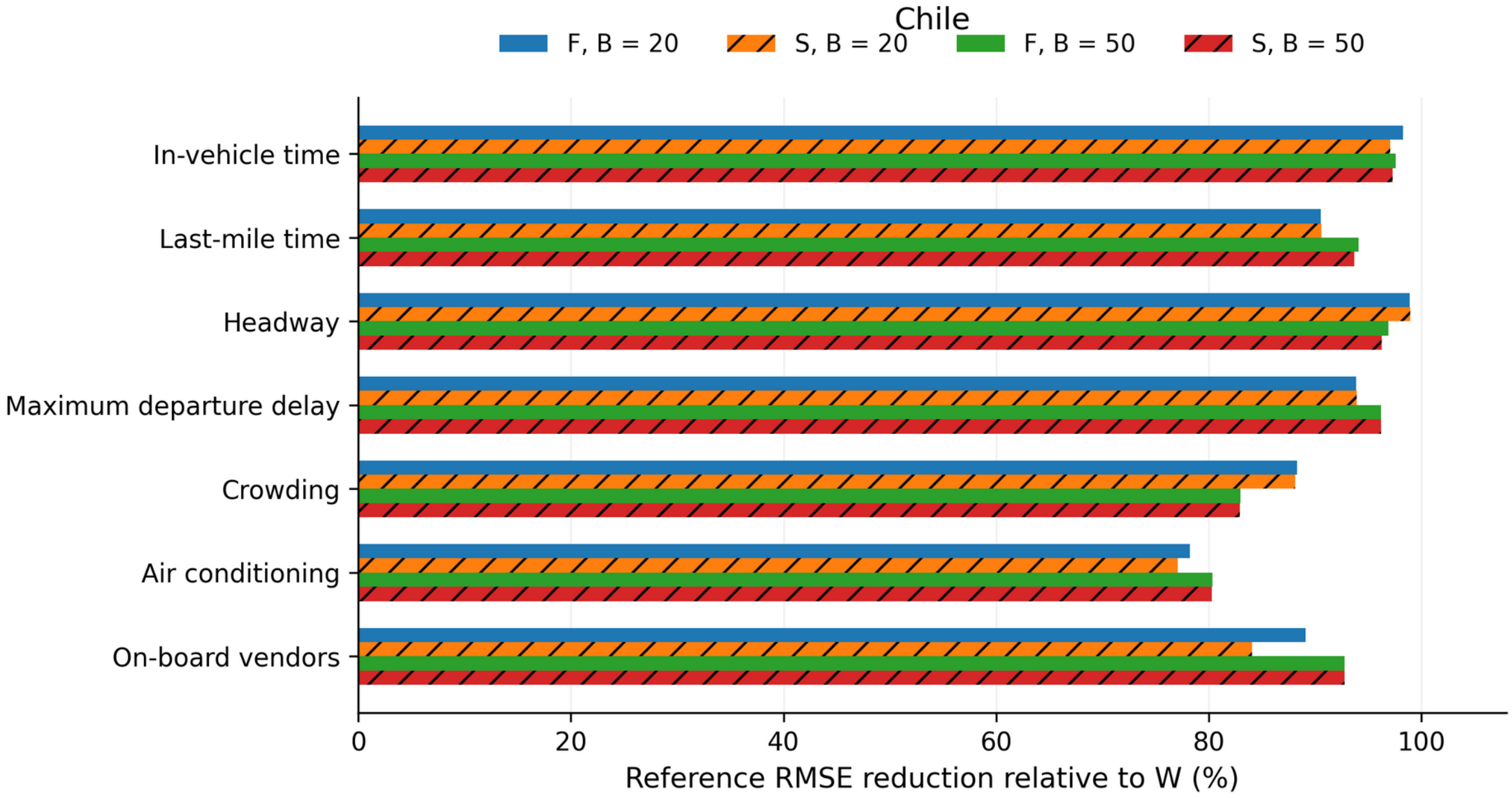

Fig. 4(b). Chile: reference RMSE reductions for all directly borrowed ratios.

Note: Positive values indicate lower reference RMSE than W. Each ratio is evaluated separately in its own units.

Table 6 shows the behavioural meaning of the parameter gains. At 20 respondents, Swissmetro's mean value of time (VOT) is 483.07 CHF/h under W, compared with 131.47 under F and 136.55 under S; the full-training-pool reference is 112.91 CHF/h. In Chile, the corresponding estimates are 12,224.62, 4,613.92 and 4,458.44 CLP/h, against a reference of 4,273.50 CLP/h. Both borrowing models also have lower mean absolute error, with absolute VOT errors improving on eight of nine Swissmetro paths and all five Chilean paths. The priors therefore help stabilise a substantively important time–cost trade-off when human observations are scarce.

| Case and unit | B / K | LLM centre | Full-pool W reference [95% CrI] | W mean (SD) | F mean (SD) | S mean (SD) |
|---|---|---|---|---|---|---|
| Swissmetro CHF/h | 20 / 9 | 202.75 | 112.91 [98.06, 130.14] | 483.07 (228.40) | 131.47 (36.41) | 136.55 (36.77) |
| Swissmetro CHF/h | 50 / 9 | 202.75 | 112.91 [98.06, 130.14] | 166.80 (181.70) | 89.08 (55.86) | 102.60 (74.42) |
| Chile CLP/h | 20 / 5 | 4,773.29 | 4,273.50 [2,048.07, 7,856.01] | 12,224.62 (21,014.19) | 4,613.92 (120.22) | 4,458.44 (636.57) |
| Chile CLP/h | 50 / 9 | 4,773.29 | 4,273.50 [2,048.07, 7,856.01] | 18,978.11 (11,143.62) | 4,623.94 (271.71) | 4,645.68 (332.65) |

Table 6. Values of time from the source, full human training pool and small samples.

Note: LLM entries are transformed pooled source MAP centres. W, F and S entries are means of posterior means across paired training repetitions, with between-repetition standard deviations in parentheses. The full-pool W reference uses 803 Swissmetro or 260 Chilean respondents; brackets give its 95% credible interval. B is human sample size and K the number of paired repetitions.

The gains are clearer for relative trade-offs than for all original utility coefficients. At 20 respondents, Swissmetro's original time, cost and GA coefficients and Chile's air-conditioning coefficient have higher reference errors, while the directly borrowed time–cost and air-conditioning ratios improve. Some service trade-offs also remain displaced from the full-pool reference. Supplementary Sections S5 and S8 report these differences alongside actual estimates and posterior intervals. The parameter results support improved estimation of several relative behavioural relationships; their implications for policy responses can be assessed through subsequent scenario evaluation.

# 6. Discussion

## 6.1. A human-updatable source of behavioural information

Building on research on LLM-derived priors and their predictive value (Capstick et al., 2025; Gouk and Gao, 2024), this study evaluates contextual mode-choice information through human-updated behavioural models. Its empirical focus is the joint assessment of prediction, human-response efficiency and behavioural trade-offs under global and group-selective borrowing. Holding human responses constant, both borrowing models provide better mean predictions and several trade-offs closer to full-sample estimates. This connects the evaluation of generated information to predictive performance and interpretable behavioural estimates.

The roles of the information sources are distinct. The LLM supplies contextual reference choices; their estimated distributions and adjustable strengths inform a prior; human observations update preferences for the target task. Final prediction retains an explicit behavioural utility structure. Compared with geographic or historical model transfer, contextual tasks offer another way to construct source information when a suitable existing model is unavailable (Koppelman et al., 1985; Karasmaa and Pursula, 1997; Santoso and Tsunokawa, 2010). The contribution to established borrowing methods is this source construction and its empirical travel-behaviour evaluation, rather than a claim that borrowing itself is new.

## 6.2. Sample efficiency and the choice of borrowing structure

The sample-efficiency results show how prior behavioural information can increase the value of limited human responses. The largest gains occur at small sample sizes, when the likelihood alone provides weak information about preferences. In these applications, respondent profiles and travel scenarios are already available, so the reported reductions concern the choice responses used for estimation. The observed 30% and 60% reductions illustrate this potential; response requirements in a new application will depend on its prediction target, population and available prior information. Parameter estimates provide a complementary basis for judging whether predictive improvements also produce useful time, cost and service relationships.

The similar predictive performance of F and S suggests that global borrowing is a useful starting point for these applications. Group-selective borrowing offers additional flexibility when the relevance of source information differs across attributes, but that flexibility produces little extra predictive gain here. Together, the results favour using the simplest borrowing structure that delivers useful predictions and behavioural estimates.

### 6.3. A parameter starting point for ABMs in data-poor cities

An ABM requires applicable parameters for interconnected activity, destination, scheduling and mode-choice components. Established applications obtain these through survey estimation, model transfer and repeated calibration (Castiglione et al., 2015; Gliebe et al., 2014). New cities may possess population, land-use and transport networks but lack sufficient behavioural evidence to initialise these modules. Splitting a limited survey by purpose and population makes this gap more pronounced. The problem is not simply obtaining executable software, but establishing a credible and locally updatable parameter base.

Our mode-choice findings provide submodel-level evidence for addressing that gap. A generated source distribution allows limited human records to update an uncertain reference rather than identify every relationship from diffuse priors. Transferred parameters and contextual LLM priors could jointly support initial model development, with local observations identifying differences. The potential gain is a lower information threshold for parameter preparation and localisation, while retaining human updating and interpretable behavioural structure. The study does not establish the performance of a complete ABM or replace all behavioural surveys.

Implementation can proceed module by module. Actual population profiles, activity tasks, available alternatives and service conditions define the scenarios and parameters of interest. Generated choices then inform source distributions, which local observations update. Modules passing predictive and parameter checks can be connected and evaluated for activity–travel consistency. ActivitySim's estimation workflow organises utility specifications, chooser and alternative data by submodel and supports coefficient updating (ActivitySim, n.d.), providing an organisational reference. Application must still match the platform's interfaces and the parameter meanings and likelihoods of each decision. The present cost-ratio specification cannot simply be copied to every activity model.

A stable initial ABM also requires population and employment distributions, land use, road and public transport networks, activity time windows, household coordination and vehicle-location constraints (Castiglione et al., 2015). Independent surveys, reconstructable trajectories and aggregate statistics should assess frequency, destinations, mode shares and chain structure after modules are linked. Parameter assistance does not replace these spatial, temporal and system-level inputs. Efficiency here concerns use of behavioural information and local updating, not a demonstrated reduction in whole-system simulation runtime.

This route motivates subsequent research in Xiongan New Area. Local residential and employment anchors, travel tasks and transport supply would condition initial mode-choice, first- and last-mile, and associated timing models. LLM references would inform priors updated with small local surveys, followed by activity-participation and destination modules. Urban and interurban chains would then be tested for state continuity and policy responses. The aim is a baseline model that can be updated as population and observations accumulate, building on the present evidence rather than treating generated coefficients as a finished local ABM.

### 6.4. Scope of the evidence

The evidence comes from two stated-preference mode-choice applications and establishes gains relative to a common weak-prior model. Its transferability to other populations, observed travel behaviour and activity-based model components remains to be established. Differences in borrowing performance across sex or gender groups are not evaluated. The generated source information depends on the supplied contexts and the LLM, while full-training-pool estimates provide empirical references with their own uncertainty. Further applications can examine whether the predictive and behavioural gains persist with different sources of prior information and whether improved submodels produce consistent activity–travel patterns.

## 7. Conclusions

Contextual LLM choices can provide useful parameter priors for mode choice models estimated with limited human responses. In Swissmetro and a Chilean interurban survey, global and group-selective borrowing improve mean test LogLoss across the 12 main sample sizes, with reductions of approximately 3.4% and 8.7% at 20 respondents. Relative to the mean prediction target of W with 50 respondents, the borrowing models use 60% fewer human response sets in Swissmetro and 30% fewer in Chile. At 20, 35 and 50 respondents, all directly borrowed ratios have lower reference RMSE. Actual values of time support this behavioural interpretation, while gains in original coefficients vary and F and S have similar predictive performance.

The contribution is a way to turn generated choices into behavioural information that remains adjustable through human observations. This offers a practical starting point for parameter estimation and local updating where choice data are scarce. The present evidence concerns mode choice; extending the approach to activity-based models requires evaluating additional behavioural modules and their interactions within complete activity–travel chains.

## CRediT authorship contribution statement

**Bowen Dong:** Conceptualization, Methodology, Investigation, Writing – original draft. **Zhong Cao:** Methodology. **Heng Du:** Conceptualization, Methodology. **Songxue Liu:** Conceptualization, Data curation. **Yuxuan Xing:** Data curation, Writing – original draft. **Shouyang Liu:** Data curation, Writing – original draft.

## Funding

This work was supported by the 2022 Science and Technology Plan of the Ministry of Housing and Urban-Rural Development of the People’s Republic of China, through the project “Technologies for optimising urban agglomerations and regional spatial structures, urban settlement patterns and industrial layouts under the carbon peaking and carbon neutrality goals: A case study of the Beijing–Tianjin–Hebei region” [grant number 2022-k-003]. The funder had no role in the decision to submit the manuscript for publication.

**Declarations of interest:** none.

## Data availability

The human survey data used in this study are publicly available: Swissmetro data are provided through the EPFL/Biogeme data resources (https://biogeme.epfl.ch/), and the Chilean survey dataset is available at https://doi.org/10.5281/zenodo.21270302. Model specifications, source-prior summaries and aggregate evaluation results are provided in the article and Supplementary Material.

## Declaration of generative AI and AI-assisted technologies in the manuscript preparation process

During manuscript preparation, ChatGPT (OpenAI) assisted with English-language drafting, translation and revision. ChatGPT and Codex (OpenAI) also assisted with computational implementation and code used to prepare the figures. The authors take full responsibility for the content of the manuscript.

# Supplementary material

Large language model priors for small-sample mode choice modelling

This supplement provides the prior specification, evaluation formulae, numerical settings and detailed results supporting the main manuscript. Equations and tables prefixed S are numbered independently. Author–year citations refer to the main reference list.

## S1. Prior specification and borrowing summaries

### S1.1. Common priors and source estimation

Let the complete behavioural parameter vector be $q = (\eta, \theta, \ell)$. The component $\ell = \log \sigma$ appears only in the Chilean random-intercept model, where $\sigma$ is the common standard deviation of individual alternative-specific intercepts. All target models share the weak priors in Eq. (S1), with independent baseline parameter blocks. The dimension of $\theta$ is eight for Swissmetro, and that of $\theta$ is nine for Chile. Cost magnitude and parameters without source components retain the common weak priors; main-text Table 2 specifies the borrowing scope.

$$\eta \sim N(0, 2^2), \theta \sim N_d(0, 10^2 I_d), \ell \sim N(0, 1.5^2). (S1)$$

Source and target models share utility specifications, variable coding and parameter units. In this parameterisation, the LLM-choice likelihood $L_L(q)$ and common weak prior $p_W(q)$ yield a maximum a posteriori (MAP) estimate. Its ratio components define the source centre $\hat{\theta}_L$. Eligible parameters are partitioned into $G$ non-overlapping groups, with centre $\mu_{Lg} = \hat{\theta}_{Lg}$ for group $g$. This aligns source and target parameter meanings while using the weak prior to constrain extreme source estimates.

$$\hat{q}_L = argmax_q \left\{ \log L_L(q) + \log p_W(q) \right), \mu_{Lg} = \hat{\theta}_{Lg}. (S2)$$

The source centre is the ratio component of the pooled joint MAP estimate. Swissmetro uses 760 simulated respondents and 200 respondent-level bootstrap refits, each resampling 760 complete response sets with replacement. The pooled Chilean source contains 260 respondents. Its 500 bootstrap refits resample complete response sets within two source batches of 100 and 160 respondents, preserving these sizes.

For $R_L$ bootstrap ratio estimates $\hat{\theta}^{(r)}$ with mean $\acute{\theta}^{*}$, the sample covariance is:

$$\Sigma_{boot} = \frac{1}{R_L - 1} \sum_{r=1}^{R_L} \left(\hat{\theta}^{(r)} - \acute{\theta}^{*}\right)\left(\hat{\theta}^{(r)} - \acute{\theta}^{*}\right)^T . (S2a)$$

Swissmetro uses this sample covariance directly. For Chile, the final covariance adds the weighted dispersion of the two batch MAP centres around the pooled source centre:

$$\Sigma_L = \Sigma_{boot} + \sum_{b=1}^{2} \frac{n_b}{260} \left(\hat{\theta}_{MAP,b} - \mu_L\right)\left(\hat{\theta}_{MAP,b} - \mu_L\right)^T . (S2b)$$

In Eq. (S2b), the two batch sizes are 100 and 160. The centre remains the pooled MAP ratio vector, and the additional covariance term measures dispersion of the batch MAP centres around it. Source ratio centres and marginal standard deviations are reported in Tables S10(a) and S10(b), and within-group off-diagonal covariances in Table S14.

Source information is grouped according to borrowing scope and behavioural meaning. Swissmetro uses alternative-specific constants, time, headway, age and service attributes; Chile uses time, service and comfort. Let $\Sigma_{Lg}$ denote the corresponding within-group block of the final source covariance. The Gaussian density $Q_{Lg}(\theta_g) = N(\theta_g; \mu_{Lg}, \Sigma_{Lg})$ represents information for each group. Borrowing preserves within-group covariance but does not directly incorporate cross-group covariance. This summary describes parameter centres and empirical variation conditional on the source responses and estimation procedure; its target relevance is subsequently assessed through borrowing and human data.

## S1.2. Normalised active component

The active group component is defined in main-text Eq. (2). With a zero-centred weak prior having precision $0.01I$ and Gaussian source centre and covariance, its precision and mean are:

$$\begin{matrix} P_g(a) = 0.01 I_{d_g} + a \Sigma_{Lg}^{-1}, \\ m_g(a) = P_g(a)^{-1} a \Sigma_{Lg}^{-1} \mu_{Lg}. \end{matrix} \quad (S3)$$

Because both distributions are Gaussian, the active component is $\pi_{1g} = N\left(m_g(a), P_g(a)^{-1}\right)$, with precision and mean given by Eq. (S3). Precision is the inverse covariance and describes concentration. Its centre and dispersion therefore depend jointly on the weak prior, source covariance and borrowing strength. The full normalised density is retained so that posterior comparisons of strengths and activation states correspond to the stated statistical model.

| Model | Base prior | Source activation | Continuous strength |
| --- | --- | --- | --- |
| W: weak-prior baseline | Common weak prior | No source component | Not used |
| F: global borrowing | Common weak prior | All eligible groups inactive or active | Shared a across groups |
| S: group-selective borrowing | Common weak prior | Group-specific states; sum over all combinations | Shared a across groups |

Table S1. Prior structures of W, F and S.

F and S both assign a marginal prior activation probability of 2/3 to each eligible group, but differ in their joint weights for fully inactive, fully active and partially active configurations. Their comparison evaluates these structures using identical human data. Table S1 summarises the models. Deactivating a source component does not remove its parameters from the human likelihood. Parameters without direct borrowing also remain linked to others through the joint likelihood.

### S1.3. Posterior source-use summaries

We report posterior group-activation probabilities $\gamma_g$ and effective borrowing summaries $\alpha_g$ to describe source use, as defined in Eq. (S4). $\gamma_g$ measures posterior support for adopting a group's source component; $\alpha_g$ combines activation and continuous strength. In F, all group indicators $z_g$ correspond to one global state, so both summaries are identical across groups. S has group-specific summaries. Because $z_g$ and $a$ can be posterior-dependent, $\alpha_g$ is computed from their joint posterior and interpreted alongside predictive loss.

$$\gamma_g = Pr\left(z_g = 1 \mid D_H, D_L\right), \alpha_g = E\left[a z_g \mid D_H, D_L\right]. (S4)$$

F shares one activation state across eligible groups; S permits group-specific states with a shared continuous strength. The common marginal prior activation probability is 2/3; configuration weights are given in main-text Eqs. (3) and (4).

## S2. Exact evaluation definitions

### S2.1. Scores and paired path averages

Let $M \in \{W, F, S\}$ denote a model and $h \in C_B$ a common eligible path at human sample size $B$. The fixed test set has $N$ respondents. Respondent $i$ contributes valid tasks $T_i$, with $n_i = |T_i|$ tasks and $N_{test} = \sum_{i=1}^{N} n_i$ in total. The posterior mean choice probability calculated from main-text Eq. (8) is $\overline{p}_{itj}^{M,B,h}$. The available set $A_{it}$ and observed choice $y_{it}$ follow main-text Section 3. Training size is reported in respondents, while predictive metrics are averaged over valid tasks.

The primary metric is LogLoss in main-text Eq. (9), using natural logarithms. Auxiliary metrics are the Brier score and classification accuracy in Eq. (S5). They measure squared errors between predicted probabilities and observed choice indicators, and whether the highest-probability mode matches the observed choice, respectively. The Brier score sums over available alternatives without dividing by their number; unavailable alternatives have zero probability. $1(\cdot)$ is the indicator function. Probability ties are resolved by a fixed alternative ordering shared by all models.

$$\begin{aligned} BS_{M,h}(B) &= \frac{1}{N_{test}} \sum_{i=1}^{N} \sum_{t \in T_i} \sum_{j \in A_{it}} \left(\overline{p}_{itj}^{M,B,h} - 1\left(y_{it} = j\right)\right)^2, \\ Acc_{M,h}(B) &= \frac{1}{N_{test}} \sum_{i=1}^{N} \sum_{t \in T_i} 1\left(y_{it} = arg \max_{j \in A_{it}} \overline{p}_{itj}^{M,B,h}\right). \end{aligned} (S5)$$

Each fitted model is scored on the fixed test set before scores are averaged equally over paths in $C_B$. Let $L_{M,h}(B)$ be path-level LogLoss. Eq. (S6) defines mean loss, the mean paired difference and relative reduction against W. F–S comparisons use the same path set. Accuracy is calculated as a proportion, and between-model differences are multiplied by 100 and reported in percentage points.

$$
\begin{gathered}
\overline{L}_M(B)=\frac{1}{K_B}\sum_{h\in C_B} L_{M,h}(B), \\
\Delta_M(B)=\frac{1}{K_B}\sum_{h\in C_B}\left[L_{M,h}(B)-L_{W,h}(B)\right), \qquad (S6) \\
G_M(B)=100\%\times\frac{\overline{L}_W(B)-\overline{L}_M(B)}{\overline{L}_W(B)}, M\in\{F,S\}.
\end{gathered}
$$

## S2.2. Paired resampling

Both cases use 1,000 paired resamples of training paths and test respondents. At each $B$, replicate $b$ independently samples $K_B$ path slots and $N$ respondent slots with replacement. Their multiplicities are $w_h^{(b)}$ and $v_i^{(b)}$, satisfying $\sum_h w_h^{(b)}=K_B$ and $\sum_i v_i^{(b)}=N$. Every selected respondent retains all valid tasks, and W, F and S share the replicate weights. Let $\ell_{M,h,i}(B)$ be the sum of negative log predictive probabilities over respondent $i$'s valid tasks. Eq. (S7) gives the resampled mean paired loss difference.

$$
\Delta_M^{(b)}(B)=\frac{1}{K_B}\sum_{h\in C_B} w_h^{(b)}\frac{\sum_{i=1}^{N} v_i^{(b)}\left[\ell_{M,h,i}(B)-\ell_{W,h,i}(B)\right)}{\sum_{i=1}^{N} v_i^{(b)} n_i}. (S7)
$$

The denominator in Eq. (S7) is the number of valid tasks in the resampled response sets. This preserves task-weighted evaluation rather than assigning equal scoring weight to Chilean respondents with different task counts. The resampling improvement rate in Eq. (S8) counts replicates in which the borrowing model's mean loss is strictly below W. The procedure is applied separately at each sample size. Cross-size comparisons retain model and respondent pairing within the intersection of eligible path sets.

$$
r_M(B)=\frac{100\%}{R}\sum_{b=1}^{R} 1\left(\Delta_M^{(b)}(B)<0\right), R=1000. (S8)
$$

The resampling improvement rate summarises the empirical stability of the mean predictive gain across the observed training compositions and test respondents.

Pointwise 95% percentile intervals use the 2.5th and 97.5th percentiles of the 1,000 paired resamples. Both cases use master seed 2026102801, with separate streams for training-repetition and respondent weights. Same-size and cross-size LogLoss difference intervals are reported in Tables S13 and S5, respectively.

### S2.3. Cross-size sample-efficiency search

Human choice-data efficiency is assessed through paired cross-size comparisons. Let $B$ contain the 12 main-analysis sample sizes. For $B_s < B_w$, define $C_{s,w} = C_{B_s} \cap C_{B_w}$ and $K_{s,w} = |C_{s,w}|$. Eq. (S9) gives the paired difference between a smaller-sample borrowing model and larger-sample W, and the minimum observed sample size meeting the rule. The main search requires $K_{s,w} \geq 8$.

$$
\begin{gathered}
\Delta_M \left( B_s, B_w \right) = \frac{1}{K_{s,w}} \sum_{h \in C_{s,w}} \left[ L_{M,h} \left( B_s \right) - L_{W,h} \left( B_w \right) \right), \\
B_{min,M} \left( B_w \right) = min \left\{ B_s \in B : B_s < B_w, K_{s,w} \geq 8, \Delta_M \left( B_s, B_w \right) \leq 0 \right).
\end{gathered}
\quad (S9)
$$

An empty set in Eq. (S9) is reported as “not observed”. Otherwise, the reduction is $B_w - B_{min,M} \left( B_w \right)$, divided by $B_w$ for the percentage reduction. The search uses the tested sizes without interpolation. Reductions count human response sets used in target estimation.

### S2.4. Parameter-reference errors

Parameter evaluation uses the posterior mean of W fitted to each full human training pool as a reference. Let $\xi_k$ denote quantity $k$, which may be an original utility coefficient, an attribute–cost ratio, value of time or a random-intercept standard deviation. $\hat{\xi}_{M,h,k} \left( B \right)$ is its posterior mean in one fit and $\xi_{ref,k}$ its reference value. Eq. (S10) aggregates path-specific reference deviations into root mean square error (RMSE) and the reduction relative to W.

$$
\begin{aligned}
RMSE_{M,k}(B) &= \left\{ \frac{1}{K_B} \sum_{h \in C_B} \left[ \hat{\xi}_{M,h,k}(B) - \xi_{ref,k} \right)^2 \right)^{1/2}, \\
H_{M,k}(B) &= 100\% \times \frac{RMSE_{W,k}(B) - RMSE_{M,k}(B)}{RMSE_{W,k}(B)}.
\end{aligned}
\quad (S10)
$$

Original coefficients and ratios are evaluated separately, and errors with different units are not combined. Value of time is a unit conversion of the time–cost ratio. Transformations are applied to joint posterior draws before within-fit averaging. Relative improvement is undefined when the W reference RMSE is zero. Reference RMSE summaries are reported in Section S5, and selected parameter levels in Section S8.

## S3. Numerical settings and comparison sample sizes

Posterior computation uses four NUTS chains and double precision (Hoffman and Gelman, 2014), normally with 1,500 warm-up iterations and 3,000 retained draws per chain. Diagnostic requirements are rank-normalised R-hat no greater than 1.01, bulk and tail effective sample sizes of at least 400, zero divergences, no more than 1% of iterations reaching the maximum tree depth, and finite diagnostics (Vehtari et al., 2021). Additional sampling or equivalent parameterisations are used where needed; parameter transformations retain their Jacobians.

Prediction uses 250 evenly selected posterior draws per chain, giving 1,000 draws per fit. Swissmetro evaluates fixed-coefficient choice probabilities. Chile integrates the population random-intercept distribution using Gauss–Hermite quadrature; increasing the order must change every available alternative’s log predictive probability by no more than $10^{-4}$. Test responses are used for scoring, while test-person random effects are integrated over their population distribution.

Within each sample size, prediction, parameter and borrowing summaries use the same training repetitions with valid results for all three models. Table S2 gives their number. Table S6 reports the supplementary 10- and 30-person samples.

| **Human training sample B** | **Swissmetro** | **Chile** |
| --- | --- | --- |
| 20 | 9 | 5 |
| 25 | 8 | 6 |
| 35 | 10 | 10 |
| 40 | 9 | 9 |
| 50 | 9 | 9 |
| 60 | 9 | 10 |
| 75 | 9 | 10 |
| 90 | 9 | 10 |
| 100 | 8 | 10 |
| 125 | 9 | 10 |
| 150 | 9 | 10 |
| 200 | 9 | 10 |

Table S2. Number of paired training repetitions at each main sample size.

Note: Each case uses ten nested training repetitions. Counts identify repetitions with valid results for W, F and S at each sample size.

# S4. Detailed predictive and sample-efficiency results

## S4.1. Paired-resampling direction frequencies

| Human training sample B | Swissmetro F | Swissmetro S | Chile F | Chile S |
| --- | --- | --- | --- | --- |
| 20 | 95.5% | 96.2% | 100.0% | 100.0% |
| 25 | 89.0% | 88.9% | 100.0% | 100.0% |
| 35 | 97.5% | 98.3% | 100.0% | 100.0% |
| 40 | 96.4% | 93.7% | 100.0% | 100.0% |
| 50 | 96.5% | 97.5% | 100.0% | 100.0% |
| 60 | 98.4% | 98.9% | 100.0% | 100.0% |
| 75 | 96.8% | 97.5% | 100.0% | 100.0% |
| 90 | 98.3% | 98.2% | 100.0% | 100.0% |
| 100 | 99.2% | 99.5% | 100.0% | 100.0% |
| 125 | 99.4% | 99.5% | 99.9% | 99.9% |
| 150 | 98.9% | 99.0% | 99.9% | 99.9% |
| 200 | 98.5% | 97.9% | 91.8% | 94.9% |

Table S3. Paired-resampling improvement rates of F and S relative to W.

Note: The rate is the percentage of 1,000 paired resamples with lower mean LogLoss for the borrowing model.

## S4.2. Auxiliary predictive differences

| Case | B | Model | Brier difference | Accuracy difference (pp) |
| --- | --- | --- | --- | --- |
| Swissmetro | 20 | F | −0.0235 | +4.34 |
| Swissmetro | 20 | S | −0.0227 | +4.13 |
| Swissmetro | 35 | F | −0.0125 | +1.97 |
| Swissmetro | 35 | S | −0.0116 | +1.79 |
| Swissmetro | 50 | F | −0.0095 | +1.69 |
| Swissmetro | 50 | S | −0.0087 | +1.55 |
| Chile | 20 | F | −0.0618 | +11.15 |
| Chile | 20 | S | −0.0610 | +11.10 |
| Chile | 35 | F | −0.0591 | +7.75 |
| Chile | 35 | S | −0.0597 | +7.85 |
| Chile | 50 | F | −0.0375 | +3.63 |
| Chile | 50 | S | −0.0377 | +3.69 |

Table S4. Brier and classification-accuracy differences relative to W at representative sample sizes.

Note: Differences are the borrowing model minus W. Negative Brier differences indicate smaller probability errors; positive accuracy differences indicate a larger proportion of correct classifications and are reported in percentage points.

## S4.3. Cross-size mean prediction matches

| Case | Borrowing<br>B → W B | K | F − W<br>mean [95% interval] | S − W<br>mean [95% interval] |
| --- | --- | --- | --- | --- |
| Swissmetro | 20 → 50 | 8 | −0.02332<br>[−0.06082, 0.01437] | −0.02313<br>[−0.05984, 0.01417] |
| Swissmetro | 60 → 75 | 8 | −0.00872<br>[−0.02386, 0.00780] | −0.00766<br>[−0.02195, 0.00821] |
| Swissmetro | 90 → 100 | 8 | −0.00575<br>[−0.01219, 0.00066] | −0.00553<br>[−0.01161, 0.00061] |
| Swissmetro | 150 → 200 | 9 | −0.00172<br>[−0.00823, 0.00606] | −0.00174<br>[−0.00824, 0.00604] |
| Chile | 35 → 50 | 9 | −0.03950<br>[−0.06814, −0.01582] | −0.04025<br>[−0.06974, −0.01646] |
| Chile | 35 → 75 | 10 | −0.00129<br>[−0.01541, 0.01282] | −0.00204<br>[−0.01620, 0.01138] |
| Chile | 60 → 100 | 10 | −0.00236<br>[−0.01137, 0.00709] | −0.00257<br>[−0.01132, 0.00642] |

| Case | Borrowing<br>B → W B | K | F − W<br>mean [95% interval] | S − W<br>mean [95% interval] |
| --- | --- | --- | --- | --- |
| Chile | 125 → 150 | 10 | −0.00151<br>[−0.00421, 0.00101] | −0.00154<br>[−0.00428, 0.00102] |

Table S5(a). Paired LogLoss differences and pointwise 95% bootstrap intervals for main-text Table 4.

Note: Differences are borrowing-model mean LogLoss minus W mean LogLoss, evaluated on paired training repetitions. K is the number of pairs. Brackets show pointwise 95% percentile intervals from 1,000 paired resamples.

| Borrowing B<br>→ W B | K | F − W<br>mean [95% interval] | S − W<br>mean [95% interval] | Search status |
| --- | --- | --- | --- | --- |
| 20 → 50 | 4 | −0.02468<br>[−0.04677, −0.00480] | −0.02291<br>[−0.04445, −0.00285] | K < 8 |
| 25 → 50 | 5 | −0.04762<br>[−0.08736, −0.01622] | −0.04685<br>[−0.08724, −0.01537] | K < 8 |

Table S5(b). Additional Chilean cross-size comparisons with fewer than eight pairs.

The Chilean 20- and 25-person comparisons have four and five pairs, respectively, below the eight-pair requirement for the minimum-size search.

## S4.4. Additional sample sizes

| Case | B | Common paths K | W | F | S |
| --- | --- | --- | --- | --- | --- |
| Swissmetro | 10 | 6 | 0.9294 | 0.8981 | 0.8891 |
| Swissmetro | 30 | 9 | 0.8486 | 0.8341 | 0.8338 |
| Chile | 10 | 1 | 0.8395 | 0.7505 | 0.7471 |
| Chile | 30 | 1 | 0.7631 | 0.7404 | 0.7408 |

Table S6. Mean out-of-sample LogLoss at supplementary sample sizes.

Note: The 10- and 30-person samples are supplementary and excluded from the main sample-efficiency search. With one available Chilean repetition at each size, resampling varies test-respondent composition only.

# S5. Parameter-reference details and the distribution of gains

## S5.1. Value of time

| Case | B | W | F | S | Unit |
| --- | --- | --- | --- | --- | --- |
| Swissmetro | 20 | 428.24 | 39.02 | 41.96 | CHF/h |
| Swissmetro | 50 | 179.58 | 57.81 | 70.92 | CHF/h |
| Chile | 20 | 20,408.26 | 356.99 | 598.65 | CLP/h |
| Chile | 50 | 18,072.30 | 434.08 | 486.70 | CLP/h |

Table S7. Value-of-time RMSE relative to the full-training-pool W reference.

Note: Entries are value-of-time reference RMSEs in the respective currency per hour. Value of time is converted from the time–cost ratio.

## S5.2. Original utility coefficients

| Original utility coefficient | B = 20, F | B = 20, S | B = 50, F | B = 50, S |
| --- | --- | --- | --- | --- |
| Swissmetro constant | +35.50% | +33.69% | +27.81% | +19.58% |
| Car constant | +58.56% | +57.55% | +31.16% | +21.41% |
| Travel time | −47.39% | −46.03% | −15.15% | −13.12% |
| Cost | −36.73% | −31.08% | −9.59% | −7.69% |
| Headway | +39.33% | +43.34% | +23.80% | +29.26% |
| GA pass | −66.12% | −61.27% | −9.24% | −6.28% |
| Age category | +51.31% | +51.23% | +24.47% | +17.74% |
| Car luggage | +39.61% | +37.19% | +18.27% | +21.37% |
| Seat layout | +74.06% | +72.23% | +1.48% | +1.94% |

Table S8(a). Swissmetro: reference RMSE reductions for all original utility coefficients.

Note: Positive values indicate lower RMSE than W, and negative values higher RMSE. Parameters are evaluated in their physical units; relative reductions are dimensionless. All original fixed coefficients are included, irrespective of the direction of the difference.

| Original utility coefficient | B = 20, F | B = 20, S | B = 50, F | B = 50, S |
| --- | --- | --- | --- | --- |
| Intercity bus constant | +28.12% | +28.07% | +48.72% | +49.40% |
| Rural microbus constant | +37.71% | +40.95% | +26.86% | +27.40% |
| In-vehicle time | +66.35% | +62.81% | +51.54% | +51.13% |
| Cost | +61.81% | +61.10% | +59.71% | +59.40% |
| Last-mile time | +41.07% | +39.79% | +76.64% | +76.50% |
| Headway | +62.02% | +61.77% | +79.01% | +78.84% |
| Maximum departure delay | +32.10% | +31.45% | +45.25% | +45.46% |
| Crowding | +19.73% | +18.40% | +23.32% | +23.83% |
| Air conditioning | −39.49% | −40.46% | +33.23% | +33.40% |
| On-board vendors | +0.85% | +8.78% | +73.80% | +74.07% |

Table S8(b). Chile: reference RMSE reductions for all original utility coefficients.

Note: Positive values indicate lower RMSE than W, and negative values higher RMSE. Parameters are evaluated in their physical units; relative reductions are dimensionless. All original fixed coefficients are included, irrespective of the direction of the difference.

## S5.3. Distribution of parameter improvements

At 20 Chilean respondents, F and S reduce absolute reference errors for in-vehicle time, last-mile time, headway and maximum departure-delay ratios on all five training repetitions. At 50 Swissmetro respondents, headway-ratio RMSE falls by 59.23% for F and 42.99% for S, while absolute errors improve on 2/9 repetitions. This pattern indicates that part of the RMSE gain comes from reducing large deviations.

Parameter gains vary with sample size and representation. At 150 Chilean respondents, both F and S improve 7/7 directly borrowed ratios and 4/10 original coefficients. At 100 Swissmetro respondents, value-of-time reference RMSE increases by 23.37% and 20.39%, respectively.

## S6. Borrowing states across sample sizes

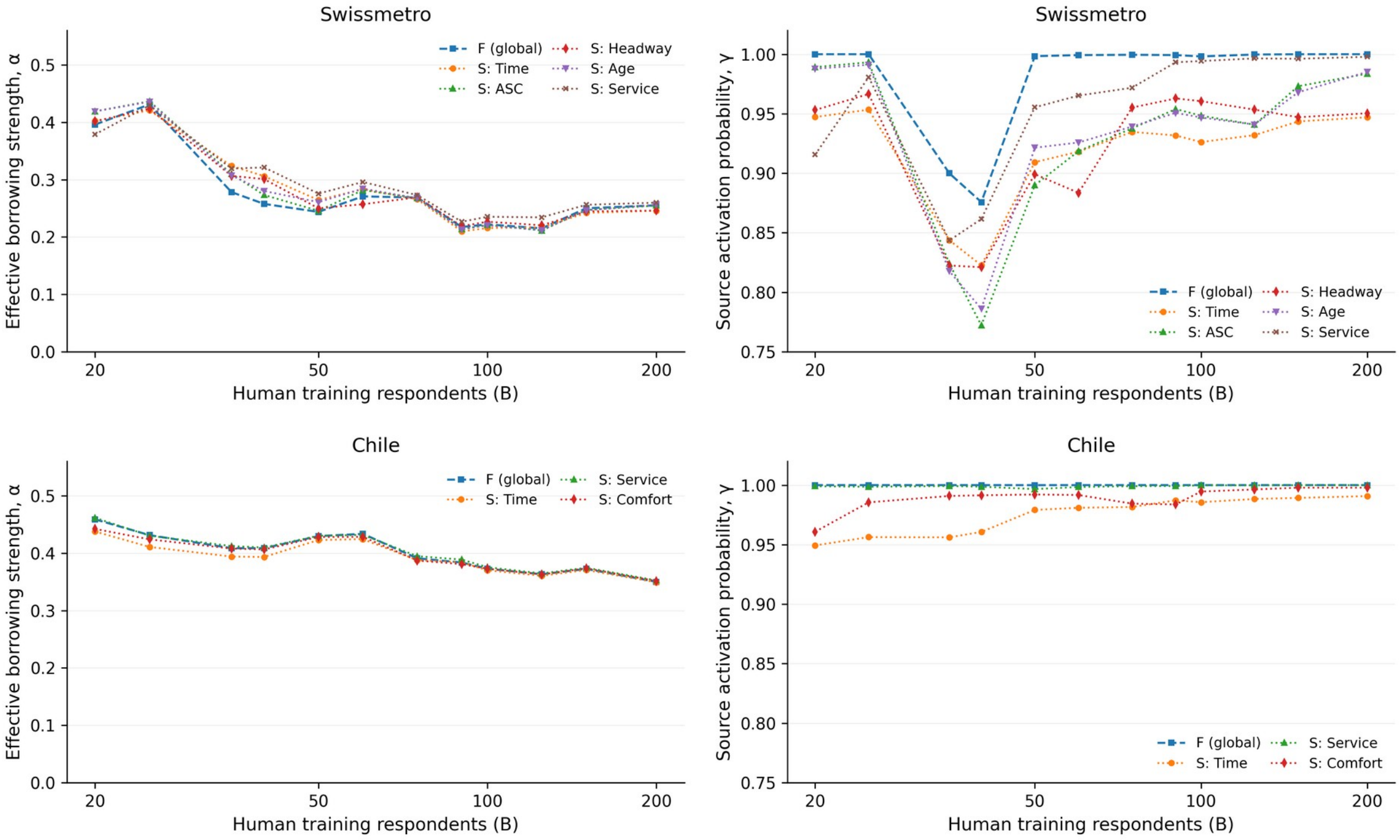

Fig. S1. Effective borrowing strength and posterior source-activation probabilities.

Note: Swissmetro is in the top row and Chile in the bottom row; effective strength $\alpha$ is on the left and activation probability $\gamma$ on the right. F shares a global state across groups; S has group-specific summaries. $\alpha$ combines activation and continuous strength, not a fixed LLM share in final coefficients.

## S7. Source construction and parameter summaries

### S7.1. Source respondents and generation settings

The Swissmetro source comprises 760 training-pool respondents with nine choice tasks each. The Chilean source pools 260 questionnaires, each containing 13 questions; the first 12 enter source estimation, giving 3,120 choices, and the final consistency-check question is excluded. No no-trip responses occur in the selected Chilean source. Prompts supply respondent characteristics, travel context and task alternatives without the corresponding human choice answers. Test respondents are excluded from both estimation sources.

For Swissmetro annual-pass holders, prompts display annual rail charges together with an assumed annual number of comparable one-way trips, supporting comparison with per-trip car costs. The fitted source and target models code marginal rail costs as zero.

| Setting | Swissmetro | Chile |
| --- | --- | --- |
| Request model | deepseek-v4-flash | deepseek-flash |
| Period (UTC) | 12–13 September 2026 | 7–8 October 2026 |
| Source respondents | 760 | 260 |
| Questions requested / modelled | 9 / 9 | 13 / 12 |

Table S9. Source generation model, period and questionnaire size.

The original prompts are in Chinese. Table S9 reports the request models, generation periods and questionnaire sizes.

## S7.2. Source parameter centres and covariance summaries

Tables S10(a) and S10(b) list the source ratio centres and marginal standard deviations. The normalised active prior also depends on the weak prior and borrowing strength (Eq. S3). Within-group covariance blocks enter the source factors.

Table S14 reports the unique off-diagonal elements of the within-group source covariance blocks. Diagonal elements are the squares of the source standard deviations in Tables S10(a) and S10(b); cross-group covariances do not enter the source factors.

| Parameter | Centre | Source SD | Ratio unit | Borrowing group |
| --- | --- | --- | --- | --- |
| ASC_SM | 0.189381 | 0.421187 | 100 CHF / indicator | ASC |
| ASC_Car | 0.730628 | 0.450150 | 100 CHF / indicator | ASC |
| B_Time | −3.379091 | 0.749386 | CHF / minute | Time |
| B_Headway | −0.207981 | 0.156486 | CHF / minute | Headway |
| B_GA | 3.765033 | 2.058311 | 100 CHF / coded unit | None |
| B_Age | −0.077304 | 0.145595 | 100 CHF / coded unit | Age |
| B_Luggage | −0.204756 | 0.143581 | 100 CHF / coded unit | Service |

| Parameter | Centre | Source SD | Ratio unit | Borrowing group |
|---|---|---|---|---|
| B_Seats | 1.478203 | 0.378528 | 100 CHF / coded unit | Service |

Table S10(a). Complete Swissmetro source ratio centre and marginal source standard deviation.

Note: Source SD is the square root of the final source-covariance diagonal. “None” indicates that the parameter receives no direct source component.

| Parameter | Centre | Source SD | Ratio unit | Borrowing group |
|---|---|---|---|---|
| asc_bus | −2.119797 | 0.472215 | 1,000 CLP / indicator | None |
| asc_micro | −5.730752 | 1.016002 | 1,000 CLP / indicator | None |
| time_10min | −0.795548 | 0.085527 | 1,000 CLP / 10 minutes | Time |
| lmt_10min | −0.993140 | 0.101677 | 1,000 CLP / 10 minutes | Service |
| headway_10min | −0.221569 | 0.056144 | 1,000 CLP / 10 minutes | Service |
| var_10min | −0.417609 | 0.128972 | 1,000 CLP / 10 minutes | Service |
| crowding | −1.867589 | 0.251041 | 1,000 CLP / coded unit | Comfort |
| aircon | 2.058673 | 0.288180 | 1,000 CLP / coded unit | Comfort |
| vendors | −0.611964 | 0.251116 | 1,000 CLP / coded unit | Comfort |

Table S10(b). Complete Chile source ratio centre and marginal source standard deviation.

Note: Source SD is the square root of the final source-covariance diagonal. “None” indicates that the parameter receives no direct source component.

## S8. Actual behavioural estimates and posterior intervals

Tables S11 and S12 report selected time and service trade-offs. Source values are unit conversions of the pooled MAP ratio centres. Value of time measures willingness to pay for an hour of travel-time savings. Given the variable scaling in main-text Section 4.1, it is calculated by multiplying the time–cost ratio by −60 in Swissmetro (CHF/h) and −6,000 in Chile (CLP/h). The reference is W fitted to the full human training pool: 803 Swissmetro or 260 Chilean respondents. Its equal-tailed 95% credible interval is calculated from transformed joint posterior draws.

| Case and quantity | Unit | LLM source centre | Full-pool W mean<br>[95% credible interval] |
|---|---|---|---|
| Swissmetro<br>Travel time | CHF/hour | 202.75 | 112.91<br>[98.06, 130.14] |
| Swissmetro<br>Headway reduction | CHF/minute | 0.21 | 1.11<br>[0.75, 1.49] |

| Case and quantity | Unit | LLM source centre | Full-pool W mean<br>[95% credible interval] |
| --- | --- | --- | --- |
| Swissmetro<br>Seat layout | CHF/coded unit | 147.82 | 92.30<br>[60.13, 127.14] |
| Chile<br>Travel time | CLP/hour | 4,773.29 | 4,273.50<br>[2,048.07, 7,856.01] |
| Chile<br>Headway reduction | CLP/minute | 22.16 | 20.79<br>[−3.62, 51.00] |
| Chile<br>Air conditioning | CLP/coded unit | 2,058.67 | 643.25<br>[−72.84, 1,541.21] |

Table S11. Selected source centres and full-training-pool W reference estimates.

Headway values measure willingness to pay for a one-minute reduction: they equal minus the headway–cost ratio in Swissmetro (CHF/minute) and minus 100 times that ratio in Chile (CLP/minute). Seat-layout and air-conditioning cost equivalents equal 100 and 1,000 times their respective ratios, per unit increase in the coded attribute, in CHF and CLP respectively.

| Case and quantity | B / K | W<br>mean (SD) | F<br>mean (SD) | S<br>mean (SD) |
| --- | --- | --- | --- | --- |
| Swissmetro<br>Travel time | 20 / 9 | 483.07<br>(228.40) | 131.47<br>(36.41) | 136.55<br>(36.77) |
| Swissmetro<br>Travel time | 50 / 9 | 166.80<br>(181.70) | 89.08<br>(55.86) | 102.60<br>(74.42) |
| Swissmetro<br>Headway reduction | 20 / 9 | 4.10<br>(5.04) | 0.23<br>(0.15) | 0.32<br>(0.23) |
| Swissmetro<br>Headway reduction | 50 / 9 | 1.53<br>(1.92) | 0.38<br>(0.21) | 0.71<br>(1.04) |
| Swissmetro<br>Seat layout | 20 / 9 | 158.66<br>(539.61) | 82.78<br>(89.95) | 74.75<br>(107.24) |
| Swissmetro<br>Seat layout | 50 / 9 | 13.95<br>(213.96) | 45.61<br>(81.50) | 43.75<br>(103.02) |
| Chile<br>Travel time | 20 / 5 | 12,224.62<br>(21,014.19) | 4,613.92<br>(120.22) | 4,458.44<br>(636.57) |
| Chile<br>Travel time | 50 / 9 | 18,978.11<br>(11,143.62) | 4,623.94<br>(271.71) | 4,645.68<br>(332.65) |
| Chile<br>Headway reduction | 20 / 5 | 181.40<br>(310.82) | 23.02<br>(3.03) | 22.78<br>(2.89) |
| Chile<br>Headway reduction | 50 / 9 | 87.97<br>(174.80) | 24.46<br>(4.36) | 25.00<br>(5.38) |
| Chile<br>Air conditioning | 20 / 5 | 4,780.96<br>(4,088.75) | 1,803.06<br>(347.45) | 1,846.87<br>(436.35) |

| Case and quantity | B / K | W<br>mean (SD) | F<br>mean (SD) | S<br>mean (SD) |
| --- | --- | --- | --- | --- |
| Chile<br>Air conditioning | 50 / 9 | 3,725.35<br>(4,500.38) | 1,624.06<br>(333.52) | 1,624.66<br>(346.00) |

Table S12. Small-sample parameter levels across training repetitions.

Units are as in Table S11. Each W/F/S cell gives the mean of the fit-specific posterior means; parentheses give their standard deviation across training repetitions. These describe between-sample variation.

## S9. Same-size predictive differences

| B | K | F − W mean [95% interval] | S − W mean [95% interval] |
| --- | --- | --- | --- |
| 20 | 9 | −0.02934 [−0.06436, 0.00609] | −0.02965 [−0.06290, 0.00479] |
| 25 | 8 | −0.01466 [−0.04204, 0.00944] | −0.01427 [−0.04064, 0.00979] |
| 35 | 10 | −0.02091 [−0.04433, 0.00000] | −0.01900 [−0.04076, −0.00173] |
| 40 | 9 | −0.01693 [−0.04320, 0.00082] | −0.01333 [−0.03911, 0.00264] |
| 50 | 9 | −0.01316 [−0.02610, 0.00101] | −0.01254 [−0.02458, 0.00001] |
| 60 | 9 | −0.01665 [−0.03379, −0.00194] | −0.01557 [−0.03101, −0.00172] |
| 75 | 9 | −0.00962 [−0.01890, 0.00052] | −0.00941 [−0.01721, −0.00011] |
| 90 | 9 | −0.00865 [−0.01596, −0.00074] | −0.00834 [−0.01523, −0.00084] |
| 100 | 8 | −0.00749 [−0.01345, −0.00124] | −0.00723 [−0.01270, −0.00151] |
| 125 | 9 | −0.00570 [−0.01044, −0.00113] | −0.00575 [−0.01001, −0.00150] |
| 150 | 9 | −0.00608 [−0.01037, −0.00107] | −0.00610 [−0.01025, −0.00126] |
| 200 | 9 | −0.00427 [−0.00798, −0.00021] | −0.00417 [−0.00788, −0.00010] |

Table S13(a). Swissmetro: paired same-size LogLoss differences and pointwise 95% bootstrap intervals.

Note: Differences are borrowing-model mean LogLoss minus W mean LogLoss at the same human sample size. B is the number of human training respondents and K the number of paired training repetitions. Brackets show pointwise 95% percentile intervals from 1,000 paired resamples. Negative differences indicate lower mean LogLoss for the borrowing model.

| B | K | F − W mean [95% interval] | S − W mean [95% interval] |
|---|---|---|---|
| 20 | 5 | −0.07652 [−0.10363, −0.05204] | −0.07536 [−0.10307, −0.05158] |
| 25 | 6 | −0.08755 [−0.11503, −0.05682] | −0.08683 [−0.11388, −0.05631] |
| 35 | 10 | −0.07166 [−0.09790, −0.04296] | −0.07241 [−0.09851, −0.04343] |
| 40 | 9 | −0.06149 [−0.08861, −0.03463] | −0.06167 [−0.08861, −0.03460] |
| 50 | 9 | −0.04652 [−0.07248, −0.02377] | −0.04678 [−0.07236, −0.02398] |
| 60 | 10 | −0.03470 [−0.05207, −0.01917] | −0.03492 [−0.05210, −0.01929] |
| 75 | 10 | −0.02064 [−0.03257, −0.01009] | −0.02049 [−0.03240, −0.01004] |
| 90 | 10 | −0.01139 [−0.02012, −0.00466] | −0.01158 [−0.02055, −0.00476] |
| 100 | 10 | −0.01119 [−0.01878, −0.00512] | −0.01143 [−0.01948, −0.00526] |
| 125 | 10 | −0.00596 [−0.01013, −0.00251] | −0.00599 [−0.01027, −0.00253] |
| 150 | 10 | −0.00298 [−0.00538, −0.00104] | −0.00283 [−0.00525, −0.00087] |
| 200 | 10 | −0.00087 [−0.00219, 0.00040] | −0.00103 [−0.00236, 0.00017] |

Table S13(b). Chile: paired same-size LogLoss differences and pointwise 95% bootstrap intervals.

Note: Differences are borrowing-model mean LogLoss minus W mean LogLoss at the same human sample size. B is the number of human training respondents and K the number of paired training repetitions. Brackets show pointwise 95% percentile intervals from 1,000 paired resamples. Negative differences indicate lower mean LogLoss for the borrowing model.

# S10. Within-group source covariance

| Case | Group | Parameter 1 | Parameter 2 | Covariance |
|---|---|---|---|---|
| Swissmetro | ASC | ASC_SM | ASC_Car | 0.1724580515 |
| Swissmetro | Service | B_Luggage | B_Seats | −0.0183618488 |
| Chile | Service | lmt_10min | headway_10min | 0.0009184648 |
| Chile | Service | lmt_10min | var_10min | 0.0019922146 |
| Chile | Service | headway_10min | var_10min | 0.0047444414 |
| Chile | Comfort | crowding | aircon | −0.0620585318 |
| Chile | Comfort | crowding | vendors | 0.0445321532 |
| Chile | Comfort | aircon | vendors | −0.0462034525 |

Table S14. Off-diagonal elements of the within-group source covariance matrices.

Note: Parameter names and units follow Tables S10(a) and S10(b). Each entry is a covariance, with units equal to the product of its two parameter units. Diagonal elements are the squares of the source standard deviations in those tables. Only unique within-group off-diagonal entries are shown; single-parameter groups have none. Cross-group covariances do not enter the source factors.